\documentclass{article}

\usepackage{microtype}
\usepackage{graphicx}
\usepackage{subcaption}
\usepackage{booktabs}
\usepackage{multirow}
\usepackage[table]{xcolor}
\definecolor{resetrow}{HTML}{EFF6FF}

\usepackage{hyperref}

\usepackage[preprint]{icml2027}
\hypersetup{pdfsubject={Preprint}}

\usepackage{amsmath}
\usepackage{amssymb}
\usepackage{mathtools}
\usepackage{amsthm}

\usepackage[capitalize,noabbrev]{cleveref}

\theoremstyle{plain}
\newtheorem{theorem}{Theorem}[section]
\newtheorem{proposition}[theorem]{Proposition}

\theoremstyle{definition}

\theoremstyle{remark}
\newtheorem{remark}[theorem]{Remark}

\icmltitlerunning{Smoke Before Fire: Sequential VLA Failure Detection for Timely RUA Intervention}

\usepackage{etoolbox}
\newcommand{\preprintAuthors}{%
  \icmlsetsymbol{corresponding}{*}
  \begin{icmlauthorlist}
    \icmlauthor{Guiyi Wu}{zju}
    \icmlauthor{Zicheng Zhu}{cuhksz}
    \icmlauthor{Siyuan Xu}{cuhksz,corresponding}
  \end{icmlauthorlist}
  \icmlaffiliation{zju}{Zhejiang University\newline}
  \icmlaffiliation{cuhksz}{The Chinese University of Hong Kong, Shenzhen}
  \icmlcorrespondingauthor{Siyuan Xu}{siyuanxu26@cuhk.edu.cn}
}
\newcommand{\preprintNotice}{%
  \begin{NoHyper}
    \patchcmd{\printAffiliationsAndNotice}
      {{ }Correspondence to:}
      {\newline Guiyi Wu \textless{}3230101731@zju.edu.cn\textgreater{}\newline
       \textsuperscript{*}Correspondence to:}
      {}{\PackageError{authors}{Cannot format author contacts}{Check icml2027.sty}}%
    \printAffiliationsAndNotice{}%
  \end{NoHyper}%
}

\begin{document}

\twocolumn[
  \icmltitle{Smoke Before Fire: Sequential VLA Failure Detection\texorpdfstring{\\}{ }for Timely Robot-Use Agent Intervention}

  \preprintAuthors
  \icmlkeywords{Vision-Language-Action Models, Online Failure Detection, Sequential Change-Point Detection, Shiryaev-Roberts, Robot-Use Agents}

  \vskip 0.3in
]

\preprintNotice

\begin{abstract}
  Early failure detection for frozen vision-language-action (VLA) policies
  remains a key challenge for enabling timely intervention by upper-level
  robot-use agents (RUAs), as existing monitors rely on monotonic accumulation
  or time-varying conformal bands that drift or destabilize across unseen
  tasks. In contrast, sequential change-point detection naturally accumulates
  sustained anomalies while resetting after transient false scares. Motivated
  by this, we propose \mbox{\textbf{ReSET}} (\textbf{Re}setting \textbf{S}equential
  \textbf{E}vidence \textbf{T}esting), a lightweight causal monitor that tracks
  ordered action-chunk evolution using only binary episode-level supervision.
  \mbox{ReSET} trains a three-branch relative sequence model with a
  length-normalized terminal objective and supermartingale regularization, and
  deploys the self-resetting Shiryaev--Roberts recursion with a constant
  threshold from inner leave-one-task-out calibration. Experiments across seven
  cohorts spanning three VLAs and three benchmarks show that one
  \mbox{ReSET} model per fold outperforms strong monitoring baselines in
  timeliness and stability, while boosting closed-loop \mbox{LIBERO-10}
  520-step success by $+5.0$\,pp over the native VLA and $+10.5$\,pp over
  \mbox{Hide-and-Seek} at $3.5\times$ lower token cost.
\end{abstract}

\section{Introduction}
\label{sec:intro}

{\small\emph{``A little fire is quickly trodden out; which, being suffered, rivers cannot quench.''}\\[-0.1em]
\hspace*{\fill}--- William Shakespeare, \emph{Henry VI, Part 3}\par}
\vskip 0.06in

Consider a robotic arm pouring a glass of water whose low-level policy begins producing unreliable actions and jittering near the rim. Waiting until the final outcome is observed to trigger recovery is already too late, as the water has spilled onto the user's clothes. To prevent such irreversible failures, an upper-level vision-language model (VLM) must step in while the rollout is still recoverable. Recent vision-language-action (VLA) policies \citep{brohan2023rt2,kim2024openvla,octo2024,black2024pi0,pi05_2025,liu2025rdt,kim2025oft,pertsch2025fast,yuan2026fastwam,zhao2026fasterwam} enable fast reactive control by predicting multi-step action chunks \citep{zhao2023act,chi2023diffusion}, yet frozen VLAs often fail silently under distribution shift or on unseen tasks without signaling an error. Conversely, VLM-based planners, failure reasoners, and robot-use agents (RUAs) \citep{ahn2022saycan,liang2023cap,liu2023reflect,huang2024rekep,shi2024yell,dai2025racer,duan2025aha,ji2025robobrain,xia2025phoenix,shi2025hirobot,bjorck2025groot,guo2026fastrua} offer semantic reasoning, 3D tool use, and closed-loop recovery, but invoking them at every control step is too slow and expensive. We therefore need a lightweight online monitor trained solely from binary episode-level labels that warns early on unseen tasks to trigger RUA takeover without disrupting successful runs.

Detecting failures early from episode-level labels alone remains difficult for existing monitors \citep{sinha2024aesop,agia2024sentinel,gu2025safe,xu2025faildetect,romer2025fiper,park2026hns,podolinsky2026vlatug}. Prior latent probes either mean-pool action chunks \citep{park2026hns} or inspect only a single token \citep{gu2025safe}, discarding both the ordered intra-chunk plan and how it shifts across steps. Meanwhile, existing online statistics suffer from opposite biases: monotonic accumulators such as SAFE \citep{gu2025safe} sum non-negative step risks and drift upward with elapsed time, causing false alarms on longer successful rollouts when episodes terminate early upon success, whereas instantaneous scorers such as Hide-and-Seek \citep{park2026hns} and temporal-consistency checks \citep{agia2024sentinel,romer2025fiper} avoid time drift but cannot accumulate persistent anomalies, trading off late detection against sensitivity to brief jitter. Finally, time-varying conformal bands \citep{ren2023knowno,xu2025faildetect,romer2025fiper,park2026hns} often destabilize on unseen tasks with shifted durations or dynamics, while unfloored quantiles over bounded scores can fall into saturation regions and cause high false-alarm rates.

\begin{figure*}[t]
  \centering
  \includegraphics[width=0.86\textwidth]{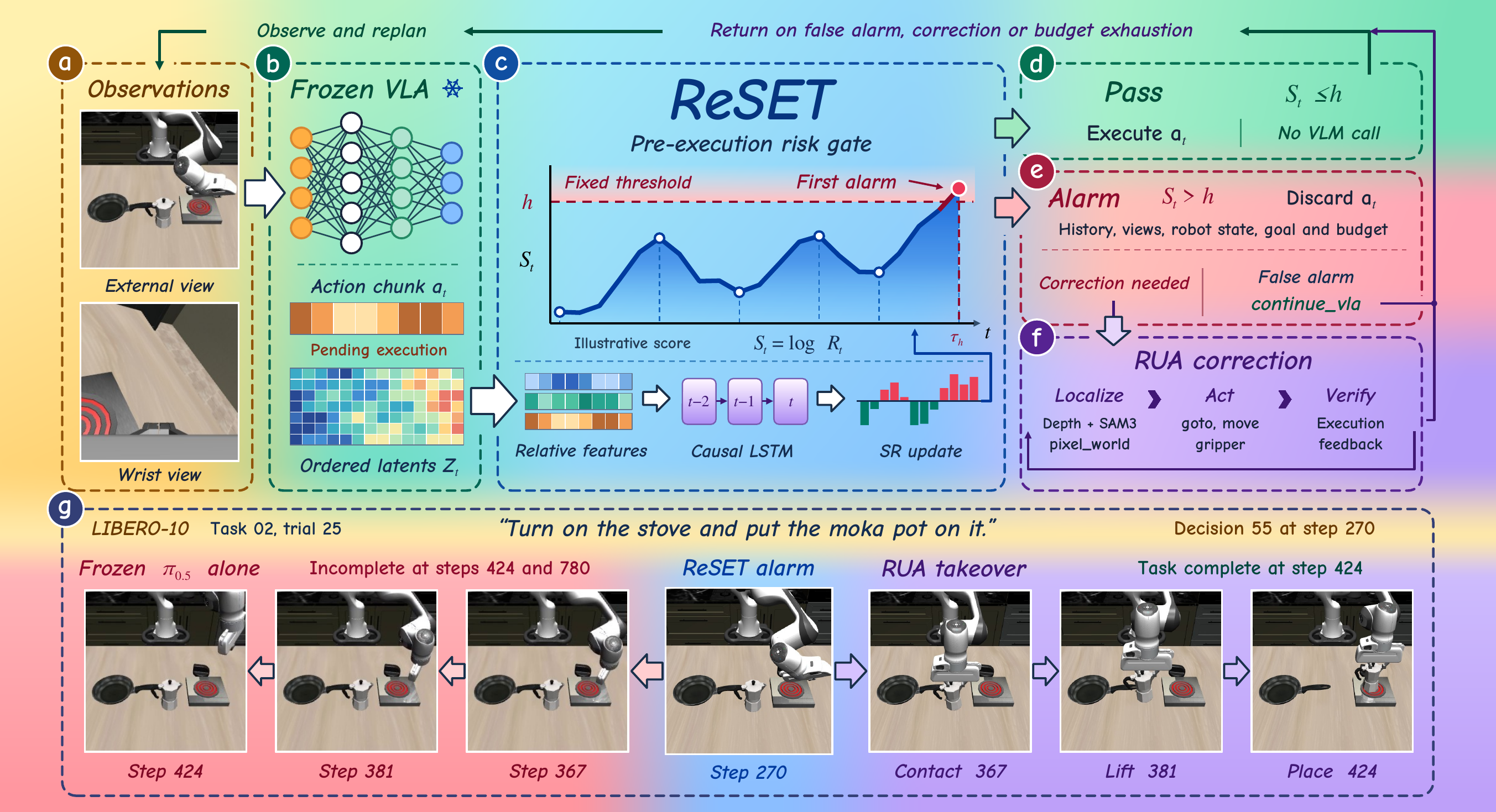}
  \caption{\textbf{Overview of \mbox{ReSET} and paired closed-loop RUA takeover.}
  \textbf{Top:} Before executing chunk $a_t$, \mbox{ReSET} encodes ordered latents $Z_t$ via three-branch relative features and a causal LSTM to update $S_t = \log R_t$, passing when $S_t \le h$ and invoking RUA correction upon the first alarm $S_t > h$.
  \textbf{Bottom:} Paired LIBERO-10 rollout (\emph{Task 02, trial 25}) from the alarm at step 270: frozen $\pi_{0.5}$ alone fails to finish by steps 424 and 780, whereas RUA takeover completes the task at step 424.}
  \label{fig:overview}
\end{figure*}

To address these issues, we propose \mbox{\textbf{ReSET}} (\textbf{Re}setting \textbf{S}equential \textbf{E}vidence \textbf{T}esting), a lightweight ($\approx$1.1M-parameter) causal monitor formulated as weakly supervised sequential change-point detection (\cref{fig:overview}). Rather than pooling action latents, \mbox{ReSET} preserves all ordered tokens from the final denoising step via a shared low-dimensional projection and concatenates the current chunk embedding with its offset from the first step and its difference from the previous step before feeding the sequence into a causal recurrent network. Over bounded per-step log-evidence $\ell_t = c\tanh(u_t)$, \mbox{ReSET} decouples training from deployment: training combines a length-normalized terminal classification loss with supermartingale mass regularization and success-prefix suppression to keep nominal steps below neutral evidence, while deployment runs the self-resetting Shiryaev--Roberts recursion $R_t = (R_{t-1} + 1)e^{\ell_t}$, compounding persistent anomalies into early alarms while decaying back after transient scares. For online stopping, \mbox{ReSET} replaces time-varying conformal bands with a single constant threshold calibrated via inner leave-one-task-group-out cross-fitting with a neutral-evidence floor ($h \ge 0$), requiring no per-benchmark tuning.

We evaluate one \mbox{ReSET} model per fold under five-fold unseen-task cross-validation across seven cohorts covering FastWAM \citep{yuan2026fastwam}, FasterWAM \citep{zhao2026fasterwam}, and $\pi_{0.5}$ \citep{pi05_2025} on LIBERO/LIBERO-Plus \citep{liu2023libero,fei2025liberoplus}, RoboTwin~2.0 \citep{chen2025robotwin2}, and VLABench \citep{zhang2024vlabench} (20,500 rollouts). Versus default Hide-and-Seek \citep{park2026hns}, \mbox{ReSET} raises mean TWA by $9.18$\,pp (improving all seven cohorts) and bACC by $11.35$\,pp while cutting FPR by $24.58$\,pp; it still leads by $+7.39$\,pp under matched FCP, $+4.52$\,pp ($2.8\times$ \texttt{Det@12}) under matched neutral-floored calibration, and $+3.7$\,pp over \mbox{SAFE-MLP} at roughly half the FPR. Across 200 paired \mbox{LIBERO-10} episodes (all 10 tasks, shared 520-step budget), \mbox{ReSET-RUA} \citep{guo2026fastrua} lifts success to $82.5\%$ ($+5.0$\,pp vs.\ Native, $p{=}0.013$), beating \mbox{Hide-and-Seek} by $+10.5$\,pp ($p{=}0.0015$) at $3.5\times$ lower token cost. Our contributions are threefold:
\vspace{-4pt}
\begin{itemize}
  \setlength{\itemsep}{2pt}
  \setlength{\parskip}{0pt}
  \item We propose \mbox{\textbf{ReSET}}, a lightweight sequential change-point monitor trained from binary episode labels to trigger timely RUA takeover on frozen VLAs.
  \item We introduce an ordered three-branch relative chunk encoder, a decoupled Shiryaev--Roberts monitor with supermartingale and prefix regularization, and leave-one-task-out constant-threshold calibration with a neutral floor.
  \item Across seven cohorts (20,500 rollouts), one \mbox{ReSET} model per fold improves mean detection accuracy and timeliness, and RUA takeover boosts closed-loop recovery.
\end{itemize}

\section{Related Work}
\label{sec:related}

\paragraph{Vision-Language-Action Policies.}
Generalist manipulation policies have progressed from discrete-action VLAs \citep{brohan2023rt2,kim2024openvla,octo2024} to multi-step action-chunking models using diffusion, flow matching, or compressed action tokenization \citep{zhao2023act,chi2023diffusion,black2024pi0,pi05_2025,liu2025rdt,kim2025oft,pertsch2025fast}, alongside world-action models conditioned on future visual representations \citep{yuan2026fastwam,zhao2026fasterwam}. While fast at inference, frozen VLAs still fail silently on unseen tasks. Because these models regenerate a multi-step plan at every replanning step, their final denoising latents capture both the upcoming trajectory and its step-to-step consistency. Rather than fine-tuning the policy, \mbox{ReSET} attaches a lightweight causal monitor directly to these ordered action latents.

\paragraph{Runtime Failure Detection.}
Failure-free monitors rely on observation shift, action entropy, or temporal action consistency with conformal thresholds \citep{sinha2024aesop,agia2024sentinel,xu2025faildetect,romer2025fiper}, yet time-varying conformal bands often destabilize when unseen tasks differ in duration or dynamics. VLM-based failure reasoners \citep{liu2023reflect,duan2025aha} provide rich semantic diagnosis but are too slow to run at every control step. Closest to our setting are weakly supervised latent probes trained from binary episode outcomes without step-level failure annotations \citep{gu2025safe,park2026hns,podolinsky2026vlatug}; however, they rely on collapsed step features (mean-pooled or single-token) and either drift over time under non-negative accumulation \citep{gu2025safe} or lack cross-step accumulation under isolated scoring \citep{park2026hns}. \mbox{ReSET} instead tracks ordered relative chunk evolution via a self-resetting Shiryaev--Roberts recursion and a constant threshold calibrated by inner leave-one-task-out cross-fitting, controlling false alarms on unseen tasks without per-benchmark tuning.

\paragraph{VLM Planning and Closed-Loop Intervention.}
High-level VLM planners and dual-system architectures \citep{ahn2022saycan,liang2023cap,huang2024rekep,ji2025robobrain,shi2025hirobot,bjorck2025groot}, language- or reflection-guided recovery methods \citep{shi2024yell,mei2024replanvlm,dai2025racer,xia2025phoenix}, uncertainty-based help-seeking \citep{ren2023knowno}, and real-time robot-use agents \citep{guo2026fastrua} focus on how to reason and recover once intervention is invoked, but either run costly models continuously or rely on human triggers and post-hoc replanning. \mbox{ReSET} complements these systems with a lightweight, policy-agnostic online trigger that decides \emph{when} to hand control to an upper-level RUA while a rollout is still recoverable, before returning control to the VLA.

\section{Method}
\label{sec:method}

We formulate early VLA failure detection as weakly supervised sequential change-point detection (\cref{fig:overview,fig:reset_sr}).

\subsection{Problem Formulation}
\label{sec:problem}

Consider a frozen VLA policy $\pi_{\text{VLA}}$ executing a task with instruction $g$ over replanning steps $t = 1, \dots, T$. At step $t$, given multi-view observations $o_t$, $\pi_{\text{VLA}}$ denoises a pending action chunk $a_t$ and yields $H$ ordered final-denoising action latents $Z_t \in \mathbb{R}^{H \times 1024}$ ($H \in \{10, 32\}$). Given development rollouts $\{(Z_{i,1:T_i}, y_i)\}_{i=1}^{N}$ on tasks $\mathcal{T}_{\text{dev}}$ with only binary episode labels $y_i \in \{0, 1\}$ ($1$ failure, $0$ success) and no step-level onset annotations, a causal monitor maps $Z_{1:t}$ on unseen tasks $\mathcal{T}_{\text{unseen}}$ to a risk score $S_t$ with stopping time
\begin{equation}
  \tau_h = \inf\{\,t \ge 1 : S_t > h\,\},
  \label{eq:stopping_time}
\end{equation}
for a fixed threshold $h \in \mathbb{R}$. While $S_t \le h$, $a_t$ executes immediately with zero VLM calls; at $\tau_h$, $a_t$ is discarded and control passes to an upper-level RUA. Our goal is to detect failing unseen rollouts early while keeping false alarms low on successful executions.

\subsection{Ordered Relative Action-Chunk Encoding}
\label{sec:encoder}

\begin{figure}[t]
  \centering
  \includegraphics[width=\columnwidth]{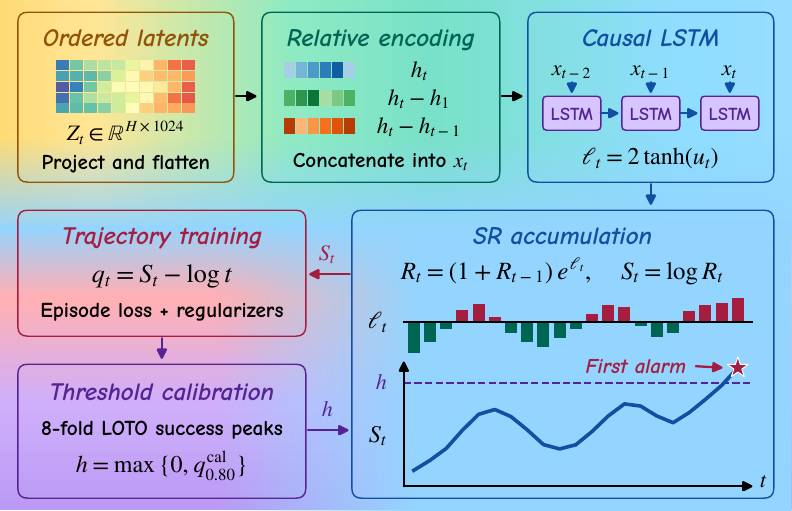}
  \vskip -0.05in
  \caption{\textbf{Internal architecture of \mbox{ReSET}.} Ordered latents $Z_t$ are projected into three-branch relative features $x_t$ and mapped by a causal LSTM to bounded increments $\ell_t = 2\tanh(u_t)$, driving self-resetting SR updates $S_t = \log R_t$, length-normalized training ($q_t$), and 8-fold LOTO calibration ($h$).}
  \label{fig:reset_sr}
  \vskip -0.08in
\end{figure}

Mean-pooling action tokens collapses the future trajectory inside each chunk and hides plan drift across steps. \mbox{ReSET} instead uses a compact ($\approx$1.1M-parameter) ordered relative encoder (\cref{fig:reset_sr}).

\paragraph{Prefix Normalization and Ordered Projection.}
We standardize $Z_t$ as $\tilde{Z}_t = (Z_t - \mu_{\text{pre}}) / \sigma_{\text{pre}}$ using statistics from only the first 12 decision steps of training episodes so timeout tails do not skew feature scale. A shared linear layer ($W \in \mathbb{R}^{8 \times 1024}, b \in \mathbb{R}^8$) compresses each token and flattens the chunk in temporal order:
\begin{equation}
  h_t = \operatorname{flatten}\!\big(\tilde{Z}_t W^\top + b\big) \in \mathbb{R}^{8H}.
  \label{eq:proj}
\end{equation}

\paragraph{Three-Branch Relative Features and Causal Evidence.}
To encode current plan semantics, global drift from initialization, and local replanning change, we form
\begin{equation}
  x_t = \big[\,h_t,\;\; h_t - h_1,\;\; h_t - h_{\max(1, t-1)}\,\big] \in \mathbb{R}^{24H}.
  \label{eq:relative}
\end{equation}
A single-layer causal LSTM (width $8H$, with cached hidden states at inference) and linear readout output a raw logit $u_t$, bounded into a per-step log-evidence increment $\ell_t = c\tanh(u_t) \in (-c, c)$ with $c = 2.0$, limiting single-step outliers while allowing negative increments to decay past suspicion.

\subsection{Decoupled Training and Self-Resetting SR Testing}
\label{sec:sr}

Given $\ell_t$ and $R_0 = 0$, \mbox{ReSET} maintains the self-resetting Shiryaev--Roberts (SR) statistic
\begin{equation}
  R_t = (R_{t-1} + 1)\,e^{\ell_t} = \sum_{k=1}^{t} \exp\!\Big(\sum_{j=k}^{t} \ell_j\Big),
  \label{eq:sr_rec}
\end{equation}
evaluated online in log-space from $S_0 = -\infty$:
\begin{equation}
  S_t = \log R_t = \operatorname{logaddexp}(0, S_{t-1}) + \ell_t.
  \label{eq:sr_log}
\end{equation}
If $\ell_{t+j}\le-\delta<0$ for $j=1,\ldots,m$, the contribution of $R_t$ to $R_{t+m}$ is at most $e^{-m\delta}R_t$ (Proposition~\ref{prop:forget}). Increments bounded below by $\delta>0$ yield an explicit delay bound (Proposition~\ref{prop:delay}).

\paragraph{Length-Normalized Training with Supermartingale Regularization.}
Directly supervising $S_T$ invites a duration shortcut since neutral increments ($\ell_t \equiv 0$) yield $R_T = T$. During training, we normalize by elapsed steps, $q_t = \log(R_t / t) = S_t - \log t$, and minimize $\mathcal{L} = \mathcal{L}_{\text{BCE}}^{\text{end}} + \lambda(\mathcal{L}_{\text{mass}} + \mathcal{L}_{\text{prefix}})$ ($\lambda = 0.1$) over class-balanced mini-batches of failing ($F$) and successful ($S$) episodes. Let $\mathcal{S}_t$ be the set of successful episodes still active at step $t$ and $\mathcal{T}_S=\{t:|\mathcal{S}_t|>0\}$. With $\phi(z)=\log(1+e^z)$, the three loss terms are
\begin{align}
  \mathcal{L}_{\text{BCE}}^{\text{end}} &= \frac{1}{2|F|}\sum_{i\in F}\phi(-q_{i,T_i})
       + \frac{1}{2|S|}\sum_{i\in S}\phi(q_{i,T_i}), \label{eq:loss_bce} \\
  \mathcal{L}_{\text{mass}} &= \frac{1}{|\mathcal{T}_S|}\sum_{t\in\mathcal{T}_S}\left[\max\!\left(0,\;\log\frac{1}{|\mathcal{S}_t|}\sum_{i\in\mathcal{S}_t} e^{\ell_{i,t}}\right)\right]^2, \label{eq:loss_mass} \\
  \mathcal{L}_{\text{prefix}} &= \frac{1}{|S|}\sum_{i\in S}\frac{1}{T_i}\sum_{t=1}^{T_i}\phi(q_{i,t}). \label{eq:loss_prefix}
\end{align}
Even with a single episode label, the sensitivity of $q_T$ to $\ell_s$ equals the total normalized weight of suffixes containing step $s$. It equals $s/T$ when all increments vanish (Proposition~\ref{prop:credit}). On successes, $\mathcal{L}_{\text{mass}}$ penalizes mean $e^{\ell_t}$ above one and $\mathcal{L}_{\text{prefix}}$ penalizes score spikes.

\paragraph{Train--Test Decoupling and Design Motivation.}
Keeping $-\log t$ at deployment requires $R_t>t e^h$ to alarm, delaying late alerts; we deploy stationary $S_t$ against a fixed boundary $A=e^h$ (Appendix~\ref{app:decouple}). Under idealized $\mathbb{E}_{H_0}[e^{\ell_t}\mid\mathcal F_{t-1}]\le1$, $R_t-t$ is a supermartingale (Remark~\ref{rem:sr_motivation}); this motivates $\mathcal{L}_{\text{mass}}$ as an empirical regularizer rather than a runtime guarantee, while actual \texttt{FPR} is controlled via inner-LOTO calibration.

\subsection{Cross-Task Calibration and RUA Takeover}
\label{sec:calib_rua}

\begin{algorithm}[t]
  \caption{\mbox{ReSET} Monitoring and RUA Takeover}
  \label{alg:reset}
  \begin{algorithmic}
    \small
    \STATE {\bfseries Input:} Frozen $\pi_{\text{VLA}}$, \mbox{ReSET}, threshold $h$, upper-level RUA
    \STATE Init $S_0 \gets -\infty$, LSTM state, $\text{taken\_over} \gets \text{false}$
    \FOR{$t = 1, \dots, T_{\max}$}
      \STATE $\pi_{\text{VLA}}(o_t, g) \to (\text{pending } a_t, Z_t)$; compute $h_t, x_t$ (\cref{eq:proj,eq:relative})
      \STATE Causal LSTM $\to u_t$; $\ell_t \gets 2\tanh(u_t)$; $S_t \gets \operatorname{logaddexp}(0, S_{t-1}) + \ell_t$
      \IF{$S_t > h$ {\bfseries and not} $\text{taken\_over}$}
        \STATE Discard $a_t$; $\text{taken\_over} \gets \text{true}$; hand scene context to RUA
        \STATE RUA triages (\texttt{continue\_vla}) or runs localize--act--verify
        \STATE {\bfseries if} succeeded {\bfseries then break}
      \ELSE
        \STATE Execute $a_t$; {\bfseries if} succeeded {\bfseries then break}
      \ENDIF
    \ENDFOR
  \end{algorithmic}
\end{algorithm}

\paragraph{Inner LOTO Calibration with Neutral Floor.}
\mbox{ReSET} fits a single threshold $h$ by eight-fold inner leave-one-task-group-out (LOTO) cross-fitting on $\mathcal{T}_{\text{dev}}$ (\cref{fig:reset_sr}). Each rollout is scored by a probe that has never seen its task. We compute the peak $M_i$ of each successful rollout and take the finite-sample $(1-\alpha)$ quantile $q^{\text{cal}}_{1-\alpha}$ of these peaks ($\alpha=0.20$). Each task with at least one success receives the same weight, divided equally among its successful rollouts. This prevents tasks with many successes from dominating the threshold. We set a floor of zero on the log threshold $h$ so that the alarm boundary in SR units satisfies $e^h\ge 1$.
\begingroup
\setlength{\abovedisplayskip}{6pt}
\setlength{\belowdisplayskip}{6pt}
\begin{equation}
  M_i = \max_{1\le t\le T_i} S_{i,t},\qquad
  h_{\text{floor0}} = \max\!\left\{0, q^{\text{cal}}_{1-\alpha}\right\}.
  \label{eq:floor0}
\end{equation}
\endgroup
A successful rollout triggers a false alarm if $M_i>h$, even when the score later falls below the threshold. Under sustained increments near $-2$, the log score approaches $-\log(e^2 - 1) \approx -1.855$ (Appendix~\ref{app:theory}). Quantiles in this region can cause severe false alarms under task shift. The neutral floor uses only successes. For lower FPR (\texttt{np20+youden}), we use both outcomes and choose the midpoint of the extreme near-optimal thresholds for inner balanced accuracy subject to $h \ge q^{\text{cal}}_{0.80}$ (Appendix~\ref{app:loto}).

\paragraph{Closed-Loop \mbox{ReSET-RUA} Takeover.}
As outlined in \cref{alg:reset,fig:overview}, \mbox{ReSET-RUA} gates each chunk $a_t$ before execution, discarding $a_t$ at the first alarm ($S_t > h$) and invoking our recovery agent built on Fast-RUA \citep{guo2026fastrua} for triage (\texttt{continue\_vla}) or bounded 3D-grounded recovery before returning to $\pi_{\text{VLA}}$ (Appendix~\ref{app:rua_protocol}).

\begin{figure*}[t]
  \centering
  \includegraphics[width=0.98\textwidth]{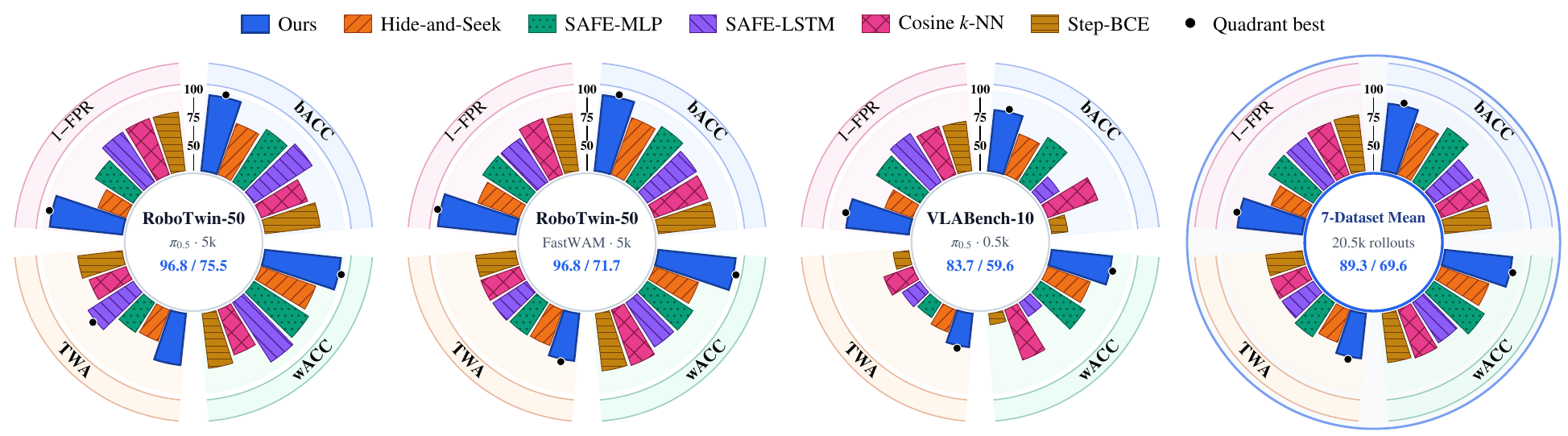}
  \vspace{-4pt}
  \caption{Unseen-task online failure detection across representative cross-suite benchmarks (50-task \mbox{RoboTwin-50} with $\pi_{0.5}$ and Fast-WAM, long-horizon \mbox{VLABench-10} with $\pi_{0.5}$) and the 7-dataset macro average (20,500 rollouts; the four \mbox{LIBERO} rings appear in Appendix~\ref{app:libero_results}). Each ring shows four higher-is-better operating metrics (\texttt{bACC}, \texttt{wACC}, \texttt{TWA}, and $1-\texttt{FPR}$; radial axis 30--100\%), with center labels giving \mbox{ReSET} (Ours, \texttt{floor0}) \texttt{bACC}/\texttt{TWA} and dots marking each quadrant's leader.}
  \label{fig:main_rings}
  \vspace{-4pt}
\end{figure*}

\section{Experiments}
\label{sec:experiments}

We evaluate \mbox{ReSET} on unseen-task online failure detection across seven benchmark--policy cohorts spanning 20,500 rollouts and 150 task--policy pairs on \mbox{LIBERO-10} \citep{liu2023libero}, \mbox{LIBERO-Plus} \citep{fei2025liberoplus}, \mbox{RoboTwin~2.0} (50 tasks) \citep{chen2025robotwin2}, and \mbox{VLABench-10} \citep{zhang2024vlabench}, paired with three frozen chunked VLAs: $\pi_{0.5}$ \citep{pi05_2025}, \mbox{Fast-WAM} \citep{yuan2026fastwam}, and \mbox{Faster-WAM} \citep{zhao2026fasterwam}. Every cohort uses a strict 5-fold outer $\times$ 8-fold inner leave-one-task-group-out (LOTO) protocol with zero task overlap and binary episode-level labels only. We compare \mbox{ReSET} (\texttt{floor0} default; \texttt{np20+youden} low-FPR) against five baseline families spanning non-parametric OOD (\textbf{Cosine $k$-NN}, \citealp{sun2022knn}), step-level classification (\textbf{Step-BCE}), monotonic accumulation (\textbf{SAFE-MLP}, \textbf{SAFE-LSTM}, \citealp{gu2025safe}), and contrastive monitoring (\textbf{Hide-and-Seek}, \citealp{park2026hns}) under canonical functional conformal calibration ($\alpha \in \{0.15, 0.20, 0.25\}$), reporting \texttt{FPR}, \texttt{wACC}, \texttt{bACC}, \texttt{TWA}, early recall (\texttt{ER}), and length-controlled equal-horizon AUROC (\texttt{Eq-12}, \texttt{Eq-min}). Full experimental design, baseline hyperparameters, metric definitions, and cohort specifications are deferred to Appendix~\ref{app:exp_design}.

\subsection{Main Comparison Across Seven Benchmarks}
\label{sec:main_comp}

\begin{table*}[t]
  \centering
  \caption{Unseen-task online failure detection (\%) averaged across all seven benchmark--policy cohorts (20,500 rollouts, 150 task--policy pairs; per-cohort results in Appendix~\ref{app:libero_results}, Table~\ref{tab:app_all_results}; 95\% CIs from 100,000 task-cluster bootstrap draws in Appendix~\ref{app:bootstrap}, Table~\ref{tab:bootstrap}). \textbf{Bold} marks the best result per metric.}
  \label{tab:main_results}
  \vspace{-1pt}
  \footnotesize
  \renewcommand{\arraystretch}{0.88}
  \setlength{\aboverulesep}{1.2pt}
  \setlength{\belowrulesep}{1.2pt}
  \setlength{\tabcolsep}{4.6pt}
  \begin{tabular}{@{}llccccccc@{}}
    \toprule
    \textbf{Method} & \textbf{Calibration} & \textbf{FPR $\downarrow$} & \textbf{wACC $\uparrow$} & \textbf{bACC $\uparrow$} & \textbf{TWA $\uparrow$} & \textbf{ER $\uparrow$} & \textbf{Eq-12 $\uparrow$} & \textbf{Eq-min $\uparrow$} \\
    \midrule
    Cosine $k$-NN \citep{sun2022knn}  & FCP ($3\alpha$)       & 21.2 & 75.1 & 74.7 & 63.0 & 70.1 & 65.3 & 72.1 \\
    Step-BCE                          & FCP ($3\alpha$)       & 20.3 & 73.5 & 71.4 & 62.4 & 62.7 & 64.8 & 72.9 \\
    SAFE-LSTM \citep{gu2025safe}      & sFCP ($3\alpha$)      & 23.6 & 72.1 & 71.1 & 62.6 & 65.5 & 63.2 & 72.9 \\
    SAFE-MLP \citep{gu2025safe}       & sFCP ($3\alpha$)      & 23.3 & 82.8 & 86.6 & 65.9 & \textbf{96.3} & 63.4 & 73.8 \\
    Hide-and-Seek \citep{park2026hns} & FCP ($3\alpha$)       & 37.3 & 74.7 & 78.0 & 60.4 & 92.8 & 65.7 & 73.5 \\
    \midrule
    \rowcolor{resetrow}
    \textbf{\mbox{ReSET} (Ours)}      & Scalar (\texttt{floor0})      & 12.7 & 89.5 & 89.3 & \textbf{69.6} & 90.8 & \textbf{69.5} & \textbf{77.0} \\
    \rowcolor{resetrow}
    \textbf{\mbox{ReSET} (Ours)}      & Scalar (\texttt{np20+youden}) & \textbf{5.9} & \textbf{92.5} & \textbf{90.4} & 67.6 & 86.2 & \textbf{69.5} & \textbf{77.0} \\
    \bottomrule
  \end{tabular}
  \vspace{-6pt}
\end{table*}

\cref{fig:main_rings} and \cref{tab:main_results} summarize detection on unseen tasks. For each operating point we pool outer predictions within a cohort and average the seven cohort metrics equally. Default \mbox{ReSET} (\texttt{floor0}) leads the five baselines in overall accuracy (\texttt{wACC} $89.5\%$), balanced accuracy (\texttt{bACC} $89.3\%$), time-weighted accuracy (\texttt{TWA} $69.6\%$), and length-controlled ranking (\texttt{Eq-12} $69.5\%$, \texttt{Eq-min} $77.0\%$), beating all five families with $p \le 0.0046$ in \texttt{TWA} and $p \le 0.0057$ in \texttt{FPR} under a 100,000-draw stratified task-cluster bootstrap across all 150 unseen tasks (Appendix~\ref{app:bootstrap}, Table~\ref{tab:bootstrap}). Its mean \texttt{FPR} is $12.7\%$, compared with $37.3\%$ for \mbox{Hide-and-Seek} and $20.3\%$--$23.6\%$ for the other baselines. The stricter \texttt{np20+youden} rule lowers \texttt{FPR} to $5.9\%$ and raises \texttt{wACC} and \texttt{bACC} to $92.5\%$ and $90.4\%$, respectively. This comes at a cost in timeliness, with \texttt{TWA} falling to $67.6\%$ and early recall to $86.2\%$.

The per-cohort results in Appendix~\ref{app:libero_results}, Table~\ref{tab:app_all_results}, show how these trade-offs depend on the policy. On \mbox{RoboTwin-50} with $\pi_{0.5}$, \mbox{ReSET} reaches $96.8\%$ \texttt{bACC} and $75.5\%$ \texttt{TWA} at $5.8\%$ \texttt{FPR}. This improves on \mbox{Hide-and-Seek} by $19.0$\,pp in \texttt{bACC} and $16.2$\,pp in \texttt{TWA}. \mbox{SAFE-LSTM} achieves higher \texttt{TWA} ($77.4\%$) with more false alarms ($17.9\%$). With \mbox{Fast-WAM} on the same benchmark, $92.1\%$ of rollouts succeed. Reducing false alarms has a particularly large effect on overall accuracy here. \mbox{ReSET} achieves $1.3\%$ \texttt{FPR} and $98.4\%$ \texttt{wACC}, while baseline false-alarm rates range from $17.6\%$ to $31.1\%$. On \mbox{VLABench-10}, \mbox{ReSET} reaches $83.7\%$ \texttt{bACC}, $59.6\%$ \texttt{TWA} and $14.6\%$ \texttt{FPR}. Its \texttt{Eq-12} of $49.0\%$ indicates that ranking at this early horizon remains difficult.

\begin{figure}[t]
  \centering
  \includegraphics[width=\columnwidth]{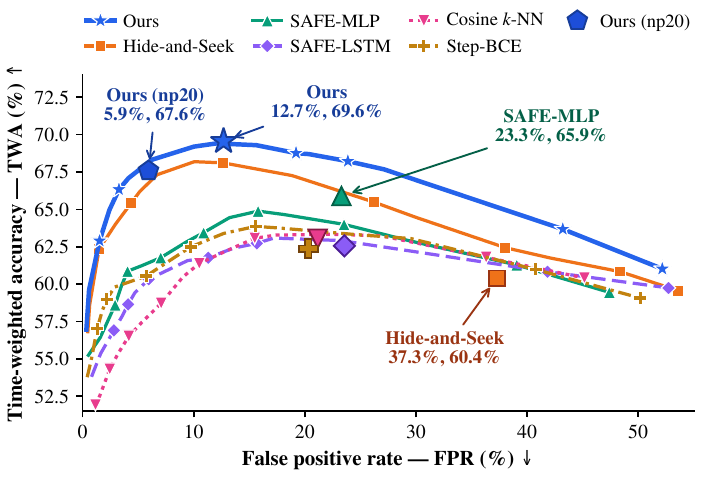}
  \vspace{-6pt}
  \caption{Full-threshold sweep under matched inner-LOTO scalar quantiles ($\alpha \in [0.005,0.50]$, seven-cohort mean). \mbox{ReSET} dominates all five baseline families in mean \texttt{TWA} across the realized \texttt{FPR} curve; markers highlight canonical operating points.}
  \label{fig:pareto}
  \vspace{-4pt}
\end{figure}

\paragraph{Threshold Sensitivity and Duration Effects.}
\cref{fig:pareto} sweeps all six families under matched inner-LOTO scalar quantiles, showing that \mbox{ReSET} dominates every baseline in mean \texttt{TWA} across the realized \texttt{FPR} curve (reaching $69.6\%$ \texttt{TWA} at $12.7\%$ \texttt{FPR} by default). Retrospective matching of realized unseen-task \texttt{FPR} ($5\%$--$20\%$; Appendix~\ref{app:matched_fpr}, Table~\ref{tab:matched_fpr}) relies on unseen test labels unavailable in deployment; even under this oracle alignment, \mbox{ReSET} leads all six families in credit $C$ and \texttt{Det@20} ($+8.5$--$14.0$\,pp over \mbox{SAFE-MLP}, $p{<}10^{-4}$; $+1.1$--$3.4$\,pp over \mbox{Hide-and-Seek}, $0.9$--$2.0$ steps earlier), while under realistic label-free rules (canonical or matched FCP/LOTO; Appendix~\ref{app:bootstrap}), \mbox{ReSET} beats \mbox{Hide-and-Seek} significantly by $+4.2$--$9.2$\,pp \texttt{TWA} ($p{\le}0.042$). To assess sensitivity to duration, we partition 14,528 successful rollouts into within-cohort duration quartiles (Appendix~\ref{app:length_drift}). A simple step counter ($s_t=t$) attains $98.0\%$ mean full-rollout AUROC because failures often run to the horizon cap. It also triggers false alarms on $70.1\%$ of successes in the longest quartile. The nonnegative sum used by \mbox{SAFE-MLP} shows a similar pattern, with \texttt{FPR} rising from $8.6\%$ in the shortest quartile to $67.2\%$ in the longest. Negative increments let the SR score fall after a transient rise (Appendix~\ref{app:mechanism}, Figure~\ref{fig:traces}), and Table~\ref{tab:persist} shows how $k$-step confirmation further trades timing credit for lower \texttt{FPR}. In the longest quartile, ReSET records $27.2\%$ \texttt{FPR} under \texttt{floor0} and $16.7\%$ under \texttt{np20+youden}. It also improves mean \texttt{Eq-12} by $3.8$\,pp over \mbox{Hide-and-Seek} and $6.1$\,pp over \mbox{SAFE-MLP}.

\paragraph{Stationary Scalar Calibration vs.\ Functional Conformal Bands.}
Time-indexed functional bands are sensitive to changes in rollout duration and phase timing. Under default functional calibration, \mbox{Hide-and-Seek} reaches $43.7\%$--$48.2\%$ \texttt{FPR} on \mbox{VLABench-10}, $\pi_{0.5}$-\mbox{RoboTwin}, and $\pi_{0.5}$-\mbox{LIBERO}. ReSET uses a fixed threshold throughout each rollout (Appendix~\ref{app:libero_results}). On Fast-WAM \mbox{LIBERO-Plus}, default ReSET has $22.8\%$ \texttt{FPR}. Across both \mbox{LIBERO-Plus} policies, \texttt{np20+youden} reduces \texttt{FPR} to $7.5\%$--$10.3\%$, compared with $19.2\%$--$20.2\%$ for \mbox{SAFE-MLP}. On \mbox{LIBERO-10} it gives $3.7\%$--$4.6\%$ \texttt{FPR}. Together with $k$-step persistence (Table~\ref{tab:persist}) and RUA \texttt{continue\_vla} triage, this provides layered false-alarm protection under unseen-task shift.

\subsection{Ablation Study}
\label{sec:ablations}

\begin{figure}[t]
  \centering
  \includegraphics[width=0.98\linewidth]{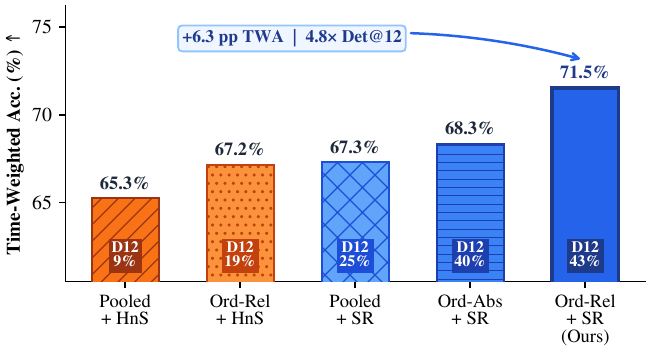}
  \vspace{-5pt}
  \caption{Feature $\times$ objective ablation (3 cohorts, 7,500 rollouts). Combining ordered relative latents with the SR objective yields a super-additive $+6.3$\,pp \texttt{TWA} gain and $4.8\times$ \texttt{Det@12}.}
  \label{fig:ablation_synergy}
  \vspace{-5pt}
\end{figure}

\begin{table}[t]
  \centering
  \caption{Calibration ablation averaged across all seven cohorts (20,500 rollouts). \texttt{tTP} is mean true-positive alarm step ($\downarrow$ earlier).}
  \label{tab:calib_ablation}
  \vspace{-1pt}
  \scriptsize
  \renewcommand{\arraystretch}{0.86}
  \setlength{\aboverulesep}{1.0pt}
  \setlength{\belowrulesep}{1.0pt}
  \setlength{\tabcolsep}{3.0pt}
  \begin{tabular}{@{}llccccc@{}}
    \toprule
    \textbf{Model} & \textbf{Calibration} & \textbf{FPR $\downarrow$} & \textbf{wACC $\uparrow$} & \textbf{bACC $\uparrow$} & \textbf{TWA $\uparrow$} & \textbf{tTP $\downarrow$} \\
    \midrule
    HnS   & FCP ($3\alpha$)      & 37.3 & 74.7 & 78.0 & 60.4 & 21.2 \\
    \midrule
    ReSET & FCP ($3\alpha$)      & 24.3 & 80.7 & 83.6 & 67.8 & \textbf{20.3} \\
    ReSET & Scalar (unfloored)   & 20.4 & 83.9 & 86.4 & 68.7 & 22.1 \\
    \rowcolor{resetrow}
    \textbf{ReSET} & \textbf{Scalar (\texttt{floor0})} & 12.7 & 89.5 & 89.3 & \textbf{69.6} & 24.5 \\
    \rowcolor{resetrow}
    \textbf{ReSET} & \textbf{Scalar (\texttt{np20})}   & \textbf{5.9} & \textbf{92.5} & \textbf{90.4} & 67.6 & 30.2 \\
    \bottomrule
  \end{tabular}
  \vspace{-5pt}
\end{table}

\paragraph{Feature $\times$ Objective Synergy and Encoder Design.}
\cref{fig:ablation_synergy} decouples representation from sequential supervision across three diverse cohorts (\mbox{VLABench-10}, \mbox{LIBERO-Plus} \mbox{Faster-WAM}, and \mbox{RoboTwin-50} $\pi_{0.5}$; 7,500 held-out rollouts under matched neutral-floored calibration). Adding ordered relative chunk features alone to \mbox{Hide-and-Seek} lifts \texttt{TWA} from $65.3\%$ to $67.2\%$ ($+1.9$\,pp), while switching to SR training and readout on mean-pooled features reaches $67.3\%$ ($+2.0$\,pp). Combining both in \mbox{ReSET} produces a super-additive jump to $71.5\%$ \texttt{TWA} ($+6.3$\,pp), quadrupling early detection within 12 steps (\texttt{Det@12}: $9.1\% \to 43.3\%$, $4.8\times$) and alarming $9.2$ steps earlier on average. Dropping the global and local difference branches (\texttt{Ord-Abs + SR}) costs $3.2$\,pp \texttt{TWA} ($-6.4$\,pp on \mbox{VLABench-10}), and Appendix~\ref{app:representation} (Table~\ref{tab:branches}) confirms that removing relative differences degrades AUROC by $16.1$\,pp. Further, controlling strictly for task identity and duration across all 133 mixed-outcome unseen tasks (Appendix~\ref{app:exec_emergence}, Table~\ref{tab:exec_emergence}), within-task AUROC rises from $61.0\%$ at $t{=}1$ (near chance on standard suites, $44.8\%$--$58.7\%$) to $77.4\%$ at the shared task horizon $T_{\min}(g)$ ($+16.5$\,pp, positive in $7/7$ cohorts vs.\ $+12.1$\,pp for \mbox{Hide-and-Seek}), confirming execution-time risk tracking rather than static initial prediction. Widening the token projection from $1024\to8$ ($1.06$M parameters) to $1024\to32$ ($3.44$M) reduces \texttt{Eq-12} AUROC by $5.6$--$6.4$\,pp across the two Fast-WAM cohorts tested (Appendix~\ref{app:width}, Table~\ref{tab:width}). On Fast-WAM LIBERO-Plus, using an 8-step rolling LSTM or retaining $-\log t$ at deployment lowers accuracy by $2.8$--$5.2$\,pp and raises \texttt{FPR} by $5$--$18$\,pp (Appendix~\ref{app:ablations}). Replacing only the recurrence under identical features, LSTM, and loss (7,500 rollouts; Appendix~\ref{app:recurrence}, Table~\ref{tab:recurrence}) confirms that zero-hyperparameter SR leads CUSUM, Direct LSTM, EWMA, and Leaky across $5\%$--$20\%$ matched \texttt{FPR} and equal-horizon AUROC.

\begin{figure}[t]
  \centering
  \includegraphics[width=0.98\linewidth]{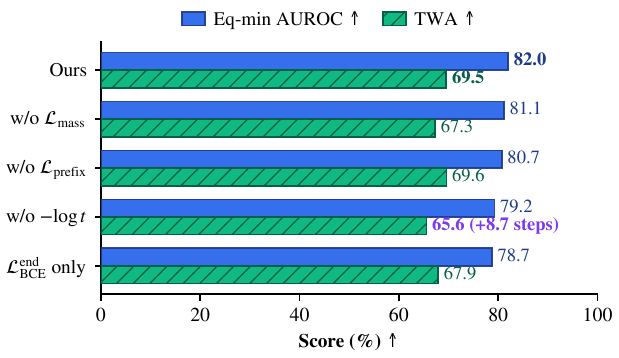}
  \vspace{-5pt}
  \caption{Loss-component ablation on \texttt{Eq-min} and \texttt{TWA} (\mbox{LIBERO-Plus} + \mbox{VLABench-10} mean). Removing $-\log t$ delays alarms by $+8.7$ steps ($-3.9$\,pp \texttt{TWA}).}
  \label{fig:ablation_loss}
  \vspace{-5pt}
\end{figure}

\begin{figure}[b]
  \centering
  \vspace{-13pt}
  \includegraphics[width=0.98\linewidth]{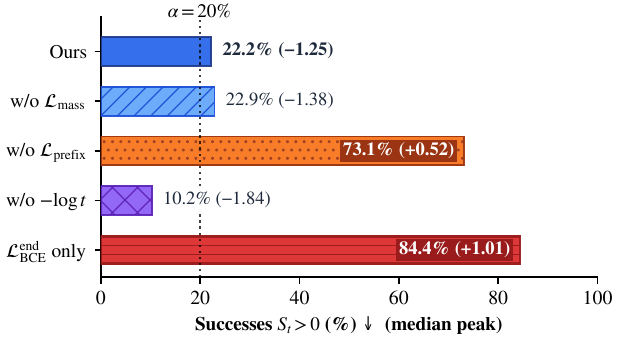}
  \vspace{-5pt}
  \caption{Neutral-floor integrity across loss ablations. Bars show the percentage of successful rollouts in which $S_t$ exceeds zero. Values in parentheses give the median peak score. We average both metrics across \mbox{LIBERO-Plus} and \mbox{VLABench-10}. The crossing rate rises from $22.2\%$ with full \mbox{ReSET} to $73.1\%$ without $\mathcal{L}_{\text{prefix}}$ and $84.4\%$ with only $\mathcal{L}_{\text{BCE}}^{\text{end}}$.}
  \label{fig:ablation_floor}
  \vspace{-5pt}
\end{figure}

\paragraph{Loss-Component Decomposition.}
\cref{fig:ablation_loss,fig:ablation_floor} dissect each term in \cref{eq:loss_bce,eq:loss_mass,eq:loss_prefix} across \mbox{LIBERO-Plus} (\mbox{Faster-WAM}) and \mbox{VLABench-10} ($\pi_{0.5}$) under identical 5$\times$8 nested LOTO splits (per-cohort numbers in Appendix~\ref{app:ablations}, Table~\ref{tab:app_loss_ablation}). Full \mbox{ReSET} leads both cohorts on length-controlled \texttt{Eq-min} ($91.3\%$ and $72.7\%$, mean $82.0\%$) and early recall ($88.7\%$). Removing training $-\log t$ exposes the duration shortcut directly: mean alarm latency jumps by $+8.7$ steps ($+17.5$ steps on \mbox{LIBERO-Plus}, $14.9 \to 32.4$), dropping \texttt{Eq-12} by $7.4$\,pp, \texttt{ER} by $5.6$\,pp, and \texttt{TWA} by $3.9$\,pp ($-7.2$\,pp on \mbox{LIBERO-Plus}). Removing $\mathcal{L}_{\text{mass}}$ delays alarms by $+2.6$ steps ($+4.6$ on \mbox{LIBERO-Plus}) and lowers \texttt{TWA} by $2.2$\,pp ($-4.2$\,pp on \mbox{LIBERO-Plus}). Removing $\mathcal{L}_{\text{prefix}}$ (or training with $\mathcal{L}_{\text{BCE}}^{\text{end}}$ alone) destroys the neutral-evidence floor: median successful episode peaks shift from $-1.25$ to $+0.52$ ($+1.01$ for BCE-only), causing $73.1\%$ ($84.4\%$) of nominal rollouts to cross $S_t > 0$ and lowering \texttt{Eq-min} to $80.7\%$ ($78.7\%$).

\paragraph{Calibration Rules and Deployment Overhead.}
\cref{tab:calib_ablation} evaluates calibration across all seven cohorts. Applying functional conformal bands to \mbox{ReSET} degrades \texttt{FPR} to $24.3\%$ ($-1.8$\,pp \texttt{TWA}), while an unfloored scalar quantile falls into the negative saturation zone ($20.4\%$ \texttt{FPR}). Enforcing the neutral floor $h \ge 0$ (\texttt{floor0}) cuts \texttt{FPR} by $7.7$\,pp and lifts \texttt{wACC} by $+5.6$\,pp to $89.5\%$, with the highest listed \texttt{TWA} ($69.6\%$). Appendix~\ref{app:matched} decouples detector quality from calibration: adopting our neutral-floored LOTO rule lifts \mbox{Hide-and-Seek} by $+4.7$\,pp \texttt{TWA}, while \mbox{ReSET} still leads under every deployable label-free rule ($+7.4$\,pp under FCP, $+4.5$\,pp and $2.8\times$ \texttt{Det@12} under neutral-floored LOTO, $+4.2$\,pp under unfloored $20\%$, all $p{\le}0.042$; and $+1.3$\,pp under \texttt{np20}). On a single A800 GPU, our $1.06$M-parameter monitor (about $4.5$\,MB) processes 105,979 decision steps in $0.147$\,s ($721\text{k}$ steps/s, $<1.4\,\mu\text{s}$/step). On \mbox{VLABench-10}, one model trained on all development tasks outperforms an eight-model ensemble in both \texttt{TWA} ($59.6\%$ vs.\ $58.2\%$) and \texttt{FPR} ($14.6\%$ vs.\ $19.3\%$).

\subsection{Closed-Loop \mbox{ReSET-RUA} Takeover}
\label{sec:closed_loop}

\begin{table}[t]
  \centering
  \caption{Full-benchmark closed-loop RUA takeover on \mbox{LIBERO-10} ($\pi_{0.5}$, 200 paired scenes across all 10 tasks, shared 520-step budget, DeepSeek reasoning-50). \mbox{ReSET-RUA} uses its low-FPR \texttt{np20+youden} threshold; \textbf{bold} marks best per column. $^\ast$/$^\ddagger$ mark significant gains vs.\ Native ($p{=}0.0129$) and HnS ($p{=}0.0015$; exact McNemar).}
  \label{tab:rua_results}
  \vspace{-2pt}
  \scriptsize
  \renewcommand{\arraystretch}{0.90}
  \setlength{\aboverulesep}{1.0pt}
  \setlength{\belowrulesep}{1.0pt}
  \setlength{\tabcolsep}{2.2pt}
  \begin{tabular}{@{}lcccccc@{}}
    \toprule
    \textbf{Trigger} & \textbf{SR $\uparrow$} & \textbf{$\Delta$ (pp)} & \textbf{Calls} & \textbf{Sv/Ls} & \textbf{Tok $\downarrow$} & \textbf{Net/100} \\
    \midrule
    Native $\pi_{0.5}$         & 77.5\% & ---     & 0.0\%  & ---     & 0.0M   & --- \\
    \mbox{Hide-and-Seek} (FCP) & 72.0\% & $-5.5$  & 62.0\% & 17/28   & 176.9M & $-8.9$ \\
    \mbox{SAFE-MLP} (sFCP)     & 79.5\% & $+2.0$  & 39.5\% & 18/14   & 124.8M & $+5.1$ \\
    \rowcolor{resetrow}
    \textbf{\mbox{ReSET-RUA} (Ours)} & \textbf{82.5\%}$^{\ast\ddagger}$ & \textbf{$+5.0$} & \textbf{18.5\%} & \textbf{12/2} & \textbf{50.9M} & \textbf{$+27.0$} \\
    \bottomrule
  \end{tabular}
  \vspace{-6pt}
\end{table}

We evaluate closed-loop recovery across all 10 \mbox{LIBERO-10} tasks ($20$ initial states/task, $200$ paired scenes) with frozen $\pi_{0.5}$ under a strict shared $520$-step budget (zero bonus steps). Each monitor uses its canonical deployable calibration from Section~\ref{sec:main_comp}: \mbox{ReSET-RUA} deploys its low-FPR \texttt{np20+youden} threshold tailored for costly VLM calls, \mbox{SAFE-MLP} uses \texttt{sFCP}, and \mbox{Hide-and-Seek} uses \texttt{FCP}. On a first alarm, the harness forks from the bit-identical MuJoCo state ($\le 10^{-8}$) and invokes our unprivileged \mbox{ReSET-RUA} framework built on Fast-RUA \citep{guo2026fastrua} (SAM3 + depth, contact feedback, Python primitives, DeepSeek reasoning effort~50, $\le 45$ turns; architecture in Appendix~\ref{app:rua_protocol}) before returning unused steps to $\pi_{0.5}$ ($10{,}970/10{,}970$ HTTP-200 calls, zero retries).

\begin{figure}[!b]
  \centering
  \includegraphics[width=0.97\linewidth]{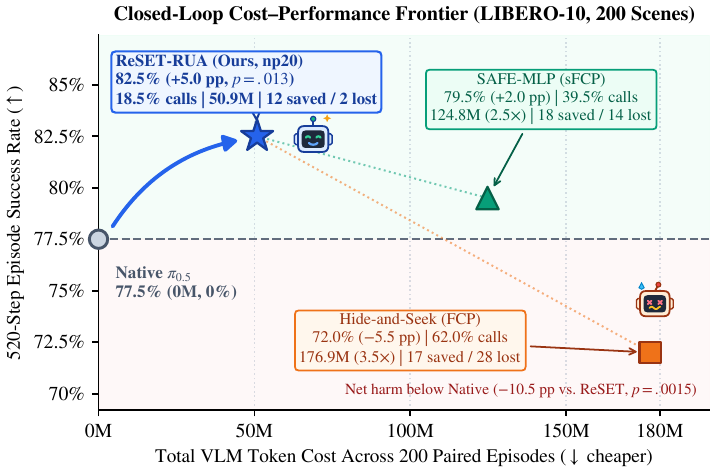}
  \vspace{-6pt}
  \caption{Closed-loop cost--performance frontier across 200 paired \mbox{LIBERO-10} episodes (shared 520-step budget). \mbox{ReSET-RUA} (\texttt{np20}) Pareto-dominates both baselines at $2.5$--$3.5\times$ lower token cost.}
  \label{fig:rua_overall}
  \vspace{-6pt}
\end{figure}

\paragraph{Pareto-Optimal Recovery and Efficiency.}
\cref{tab:rua_results,fig:rua_overall} show that \mbox{ReSET-RUA} simultaneously attains the highest $520$-step success rate ($82.5\%$), lowest takeover rate ($18.5\%$, $37$ calls), lowest token cost ($50.9$M; $46.8$\,h API wait), and fewest regressions ($2$ lost vs.\ $14$ \mbox{SAFE-MLP}, $28$ \mbox{Hide-and-Seek}). Under $10{,}000$-draw task-stratified paired bootstrap and exact McNemar tests, \mbox{ReSET-RUA} significantly beats Native $\pi_{0.5}$ by $+5.0$\,pp ($95\%$ CI $[+1.5,+8.5]$, $p{=}0.0129$) and \mbox{Hide-and-Seek} by $+10.5$\,pp ($[+5.5,+15.5]$, $p{=}0.0015$) at $3.5\times$ lower token cost ($50.9$M vs.\ $176.9$M), and leads \mbox{SAFE-MLP} by $+3.0$\,pp ($[-2.0,+8.0]$, $p{=}0.3915$) at $2.5\times$ lower cost ($5.3\times$ higher net rescues per $100$ calls: $+27.0$ vs.\ $+5.1$). Of \mbox{ReSET-RUA}'s $12$ rescues, $8$ finish under RUA and $4$ ($33\%$) finish under frozen $\pi_{0.5}$ after handback within $520$ steps, confirming collaborative recovery.

\begin{figure}[!t]
  \centering
  \includegraphics[width=1.0\linewidth]{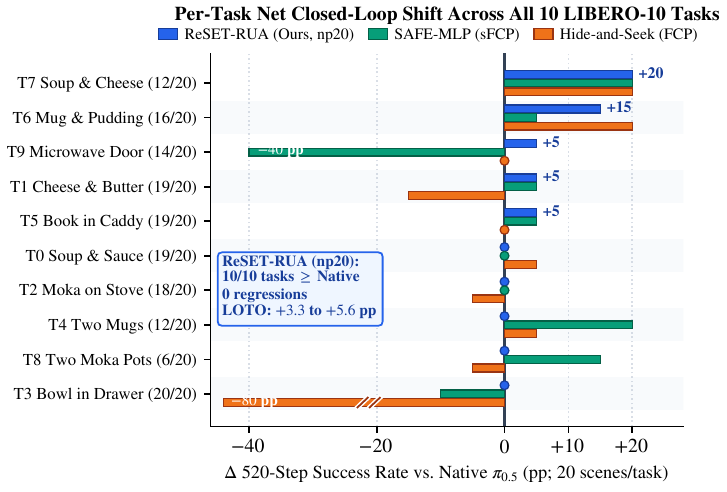}
  \vspace{-6pt}
  \caption{Per-task net shift vs.\ Native $\pi_{0.5}$ across all 10 \mbox{LIBERO-10} tasks (20 scenes/task, 520-step budget). \mbox{ReSET-RUA} (\texttt{np20}) has zero regressions ($10/10 \ge$ Native), whereas \mbox{SAFE-MLP} (T9) and \mbox{Hide-and-Seek} (T3) drop sharply.}
  \label{fig:rua_pertask}
  \vspace{-10pt}
\end{figure}

\paragraph{All-Task Robustness and Equal-Budget Controls.}
\cref{fig:rua_pertask} decomposes all $10$ tasks (Appendix~\ref{app:closed_loop}, Table~\ref{tab:app_rua_pertask}). \mbox{ReSET-RUA} achieves \textbf{zero task regressions ($10/10 \ge$ Native)}: $6$ gains (including $+20$\,pp T7, $+15$\,pp T6, and $+5$\,pp each on T9 \emph{Microwave Door}, T1, T5) and $4$ ties; leave-one-task-out drops of \emph{any} task retain $+3.33$--$+5.56$\,pp vs.\ Native ($+2.78$--$+12.22$\,pp vs.\ HnS). Conversely, false alarms cause severe drops for \mbox{SAFE-MLP} ($-40$\,pp on T9) and \mbox{Hide-and-Seek} ($-80$\,pp on T3, $-5.5$\,pp overall). Appendix~\ref{app:closed_loop} (Table~\ref{tab:app_rua_controls}) further confirms: (i) under non-reasoning DeepSeek, \mbox{ReSET} (\texttt{np20}) remains the sole monitor above Native ($78.0\%$ vs.\ $73.5\%$ SAFE, $57.0\%$ HnS, $+21.0$\,pp, $p{<}10^{-4}$); and (ii) under strict equal-$20\%$-budget $7$-arm controls on the same $200$ scenes, \mbox{ReSET@20} ranks first ($79.0\%$ vs.\ $74.5\%$ \mbox{Random@20}, $p{=}0.0117$; $76.0\%$ \mbox{Fixed@20}; $77.0\%$ \mbox{HnS@20}; $77.5\%$ \mbox{SAFE@20}).

\section{Conclusion}
\label{sec:conclusion}

We introduced \mbox{ReSET}, a lightweight sequential change-point monitor trained solely from binary episode labels to trigger timely RUA takeover on frozen VLAs. Combining ordered three-branch relative chunk encoding, decoupled length-normalized supermartingale training with stationary Shiryaev--Roberts deployment, and neutral-floored inner-LOTO scalar calibration avoids both monotonic drift and brittle conformal bands. Across seven unseen-task cohorts (20,500 rollouts), \mbox{ReSET} outperforms five baseline families in accuracy, timeliness, and false-alarm control. On 200 paired \mbox{LIBERO-10} episodes across all 10 tasks (shared 520-step budget), \mbox{ReSET-RUA} (\texttt{np20}) lifts task success to $82.5\%$ ($+5.0$\,pp, $p{=}0.013$) with zero task-level regressions, beating \mbox{Hide-and-Seek} by $+10.5$\,pp ($p{=}0.0015$) and \mbox{SAFE-MLP} by $+3.0$\,pp at $2.5$--$3.5\times$ lower VLM token cost. Remaining limitations point to concrete next steps: episode-level supervision tracks latent failure risk without ground-truth physical fault timestamps, extreme unseen-task shift can induce calibration variance (mitigated by \texttt{np20+youden}, $k$-step confirmation, and RUA triage), and physical deployment requires real-robot validation and faster contact-rich RUA skills.

\section*{Impact Statement}
This work improves the runtime safety and reliability of robotic manipulation policies by detecting impending failures early enough for supervised or autonomous recovery. All evaluations use public physics simulators; before physical deployment, monitors require hardware safety interlocks and real-robot calibration.

\newpage
\appendix
\onecolumn

\section{Theoretical Properties and Derivations}
\label{app:theory}

We first establish three deterministic, pathwise properties of the Shiryaev--Roberts (SR) recursion that hold for every individual rollout without distributional assumptions: exponential forgetting of transient evidence, an explicit detection-delay bound under sustained positive increments, and implicit temporal credit assignment under episode-level supervision. We then derive the log-space recursion and negative saturation asymptote motivating the neutral floor $h \ge 0$, and finally explain the train--test length decoupling alongside the classical SR supermartingale motivation for $\mathcal{L}_{\text{mass}}$.

\subsection{Pathwise Forgetting, Detection Delay, and Temporal Credit Assignment}
\label{app:sr_mechanism}
Consider the SR recursion $R_0 = 0$, $R_t = (R_{t-1} + 1)e^{\ell_t}$, and the stopping time $\tau_A = \inf\{t \ge 1 : R_t > A\}$ for $A = e^h \ge 1$ ($S_t = \log R_t > h \ge 0$). For any fixed increment sequence, write $L_{a:b}=\sum_{j=a}^{b}\ell_j$. Unrolling \cref{eq:sr_rec} from any step $t$ separates the contribution of the incoming state from suffixes starting after $t$:
\begin{equation}
  R_{t+m} = e^{L_{t+1:t+m}} R_t + \sum_{k=1}^{m} e^{L_{t+k:t+m}}.
  \label{eq:sr_unroll}
\end{equation}
All three propositions below are deterministic identities or inequalities that hold sequence by sequence, requiring no distributional or conditional moment assumptions.

\begin{proposition}[Exponential forgetting of transient evidence]
\label{prop:forget}
If $\ell_{t+j}\le-\delta$ for $j=1,\ldots,m$ and $\delta>0$, then
\[
 R_{t+m}\le e^{-m\delta}R_t+\frac{1-e^{-m\delta}}{e^\delta-1},
 \qquad
 |R_{t+m}-R'_{t+m}|\le e^{-m\delta}|R_t-R'_t|,
\]
where the two initial states $R_t,R'_t$ receive identical subsequent increments.
\end{proposition}
\begin{proof}
In \cref{eq:sr_unroll}, each suffix of length $r$ contributes at most $e^{-r\delta}$. Summing this geometric series for $1\le r\le m$ gives the first bound. Subtracting the expansions for $R_t$ and $R'_t$ cancels the entire suffix sum, leaving $e^{L_{t+1:t+m}}(R_t-R'_t)$, which gives the second bound.
\end{proof}
In particular, if $R_t\le1$ and $\delta\ge\log 2$, then $R_{t+1}\le2e^{-\delta}\le1$, ruling out a strict crossing of $h=0$ throughout the nominal block. Under fixed future inputs, \mbox{SAFE-MLP}'s additive sum permanently retains earlier risk, whereas an instantaneous readout cannot accumulate across steps; SR exponentially discounts past suspicion whenever nominal increments return (the recurrent hidden state of the LSTM may still modulate future increments).

\begin{proposition}[Detection delay under sustained positive evidence]
\label{prop:delay}
Fix $A=e^h\ge1$ and $\delta>0$. Suppose no alarm has occurred through step $\nu$. Define
\[
 d(A,\delta)=\left\lfloor\frac{\log\!\left(1+A(1-e^{-\delta})\right)}{\delta}\right\rfloor+1.
\]
If the next $d(A,\delta)$ increments are each at least $\delta$, then $\tau_A-\nu\le d(A,\delta)$.
\end{proposition}
\begin{proof}
For each $m$ in this block, \cref{eq:sr_unroll} gives
\[
 R_{\nu+m}\ge e^{m\delta}R_\nu+\sum_{r=1}^{m}e^{r\delta}
 \ge \frac{e^{m\delta}-1}{1-e^{-\delta}}.
\]
The right-hand side exceeds $A$ precisely when $m>\log(1+A(1-e^{-\delta}))/\delta$. The smallest such integer is $d(A,\delta)$, with the $+1$ accounting for strict crossing when the ratio is an integer.
\end{proof}
The bound is sharp at $R_\nu=0$ with constant increments $\delta$; at $h=0$ ($A=1$), even a single positive increment suffices if $R_\nu$ is near $1$, and sustained positive increments compound geometrically into early alarms. Note that $\nu$ denotes the onset of sustained positive increments in the monitor rather than a supervised physical-fault timestamp.

\begin{proposition}[Implicit temporal credit assignment from episode-level supervision]
\label{prop:credit}
Fix $T$ and regard $q_T = S_T - \log T$ as a function of $(\ell_1,\ldots,\ell_T)$. Write
\[
 q_T=\log\!\left(\frac{1}{T}\sum_{k=1}^T e^{L_{k:T}}\right),
 \qquad w_T(k)=\frac{e^{L_{k:T}}}{\sum_{r=1}^T e^{L_{r:T}}}.
\]
Holding the other increments fixed,
\[
 \frac{\partial q_T}{\partial\ell_s}=\sum_{k=1}^{s}w_T(k),
 \qquad
 0<\frac{\partial q_T}{\partial\ell_1}\le\cdots\le\frac{\partial q_T}{\partial\ell_T}=1.
\]
\end{proposition}
\begin{proof}
Each suffix starting at $k\le s$ contains $\ell_s$ exactly once, so $\partial L_{k:T}/\partial\ell_s=\mathbf{1}\{k\le s\}$. Differentiating the log-sum yields the stated cumulative sum of positive, normalized suffix weights. When $\ell_j=0$ for all $j$, $w_T(k)=1/T$ and $\partial q_T/\partial\ell_s=s/T$.
\end{proof}

\paragraph{Implications for Weak Supervision.}
Let $\sigma$ denote the sigmoid and $n_1=|F|$, $n_0=|S|$ the batch class counts. Applying the chain rule to \cref{eq:loss_bce} gives
\[
 \frac{\partial\mathcal L_{\mathrm{BCE}}^{\mathrm{end}}}{\partial\ell_s}
 =\frac{\sigma(q_T)-y}{2n_y}\sum_{k=1}^{s}w_T(k).
\]
If a late suffix starting at $k^\star$ dominates the sum ($w_T(k^\star)\ge 1-\epsilon$), early nominal steps $s < k^\star$ receive gradient weight at most $\epsilon$ while post-onset steps $s \ge k^\star$ receive weight at least $1-\epsilon$, allowing binary episode labels to concentrate failure credit after change onset without forcing early nominal prefixes of failing rollouts upward.

\subsection{Log-Space Recursion and Negative Saturation Asymptote}
\label{app:saturation}

\paragraph{Closed-Form Sum and Log-Space Equivalence.}
By induction on $t \ge 1$, the recursion $R_0 = 0$, $R_t = (R_{t-1} + 1)e^{\ell_t}$ satisfies
\begin{equation}
  R_t = \sum_{k=1}^{t} \exp\!\left(\sum_{j=k}^{t} \ell_j\right).
\end{equation}
For $t=1$, $R_1 = (0 + 1)e^{\ell_1} = e^{\ell_1}$. Assuming the identity at $t-1$, multiplying by $e^{\ell_t}$ and adding $e^{\ell_t}$ yields $R_t = \sum_{k=1}^{t}\exp(\sum_{j=k}^{t}\ell_j)$. Taking logarithms with $S_t = \log R_t$ and $S_0 = -\infty$ ($e^{S_0} = 0$) gives the overflow-free online update
\begin{equation}
  S_t = \log\!\big((e^{S_{t-1}} + 1)e^{\ell_t}\big) = \log(1 + e^{S_{t-1}}) + \ell_t = \operatorname{logaddexp}(0, S_{t-1}) + \ell_t.
\end{equation}
During offline training, letting $C_t = \sum_{j=1}^{t} \ell_j$ with $C_0 = 0$, the exact same quantity is computed in parallel across the sequence via $S_t = C_t + \log\sum_{k=1}^{t} e^{-C_{k-1}}$.

\paragraph{Negative Saturation Asymptote and Motivation for $h \ge 0$.}
Under bounded per-step increments $\ell_t = c\tanh(u_t) \in (-c, c)$, every term in the sum is strictly bounded below by the constant-negative trajectory $\ell_j \equiv -c$:
\begin{equation}
  R_t > \sum_{k=1}^{t} e^{-c(t - k + 1)} = \sum_{m=1}^{t} e^{-cm} = \frac{1 - e^{-ct}}{e^c - 1}.
\end{equation}
The lower envelope increases monotonically toward $(e^c - 1)^{-1}$, giving the limiting log score
\begin{equation}
  S_{\min}(c) = -\log(e^c - 1).
\end{equation}
If $\ell_t\to-c$, the same limit holds without monotonicity: for any $0<\epsilon<c$, eventually $\ell_t\le-(c-\epsilon)$, and Proposition~\ref{prop:forget} gives $\limsup_t R_t\le(e^{c-\epsilon}-1)^{-1}$; letting $\epsilon\downarrow0$ recovers $S_{\min}(c)$. For $c=2$, $S_{\min}(2) \approx -1.855$. Across our seven cohorts, an average of $85.5\%$ (range $73.8\%$--$97.8\%$) of held-out inner successful peaks lie strictly below $0$ (consistent with the contracting nominal regime of Figure~\ref{fig:ablation_floor}, median peak $-1.25$). Consequently, raw development quantiles fall below $0$ into this compressed negative region in $24$ of $35$ outer folds, where even mild unseen-task score fluctuations trigger false alarms; imposing the neutral-evidence floor $h \ge 0$ ($R_t > 1$) excludes alarms triggered while cumulative evidence remains negative, cutting seven-cohort mean \texttt{FPR} from $20.4\%$ to $12.7\%$ (Table~\ref{tab:calib_ablation}).

\subsection{Decoupled Training and Classical SR Motivation}
\label{app:decouple}
\label{app:sr_bound}

\paragraph{Eliminating the Neutral-Evidence Duration Shortcut.}
Under identically neutral increments ($\ell_t \equiv 0$), the raw SR statistic grows linearly as $R_t = t$ ($S_t = \log t$). Because successful manipulation episodes terminate upon completion while failures often run until timeout ($T_{\text{fail}} > T_{\text{succ}}$), supervising $S_T$ directly allows a probe to exploit $\log T$ without learning anomalous features. Dividing by elapsed steps during training sets
\begin{equation}
  q_t = \log\!\left(\frac{R_t}{t}\right) = S_t - \log t,
\end{equation}
which equals $0$ identically for all $t$ whenever $\ell_t \equiv 0$, blocking the duration shortcut (verified empirically in Figure~\ref{fig:ablation_loss}, where removing $-\log t$ delays alarms by $+8.7$ steps and lowers \texttt{TWA} by $3.9$\,pp). At deployment, however, testing $q_t > h$ would enforce a growing alarm boundary $R_t > t e^h$ that suppresses late-onset detection; deploying stationary $S_t > h$ fixes the boundary at $A = e^h$. Under a strictly contracting nominal regime $\mathbb{E}_{H_0}[e^{\ell_t}\mid\mathcal F_{t-1}]\le\rho<1$, taking expectations in \cref{eq:sr_rec} gives $\mathbb{E}_{H_0}[R_t] \le \sum_{m=1}^{t}\rho^m < \rho/(1-\rho) = O(1)$, keeping nominal scores bounded uniformly in horizon length.

\begin{remark}[Idealized classical SR motivation for $\mathcal{L}_{\text{mass}}$]
\label{rem:sr_motivation}
In classical sequential change-point detection where $\ell_t$ is an exact log-likelihood ratio satisfying the conditional supermartingale condition
\begin{equation}
  \mathbb{E}_{H_0}\!\left[e^{\ell_t} \mid \mathcal{F}_{t-1}\right] \le 1 \qquad \text{for all } t \ge 1,
  \label{eq:app_cond_super}
\end{equation}
the shifted process $M_t = R_t - t$ satisfies $\mathbb{E}_{H_0}[M_t \mid \mathcal{F}_{t-1}] = (R_{t-1}+1)\mathbb{E}_{H_0}[e^{\ell_t}\mid\mathcal{F}_{t-1}] - t \le M_{t-1}$ and is therefore an $H_0$-supermartingale with $M_0 = 0$. By Doob's optional stopping theorem on the bounded time $\tau_A \wedge W$, $A\,\mathbb{P}_{H_0}(\tau_A \le W) \le \mathbb{E}_{H_0}[R_{\tau_A \wedge W}] \le \mathbb{E}_{H_0}[\tau_A \wedge W] \le W$, yielding $\mathbb{P}_{H_0}(\tau_A \le W) \le W/A$ and $\mathbb{E}_{H_0}[\tau_A] \ge A$.
\end{remark}

\paragraph{Practical Scope (Motivation vs.\ Empirical Control).}
Remark~\ref{rem:sr_motivation} directly motivates the functional form of our batch regularizer $\mathcal{L}_{\text{mass}}$ (\cref{eq:loss_mass}), which penalizes $\log(|\mathcal{S}_t|^{-1}\sum_{i\in\mathcal{S}_t} e^{\ell_{i,t}}) > 0$ across active successes. We emphasize, however, that $\mathcal{L}_{\text{mass}}$ is a marginal empirical regularizer rather than a hard conditional constraint enforcing \cref{eq:app_cond_super}, and the classical $W/A$ bound is vacuous at $h = 0$ ($A = 1$). Empirically across all $14{,}528$ unseen-task successful rollouts in our seven cohorts, the learned increments operate strongly in the contracting regime: $\hat{\mathbb{E}}_{H_0}[e^{\ell_t}] = 0.260$ (range $0.152$--$0.430$, $7/7$ cohorts strictly $< 1$, vs.\ $\hat{\mathbb{E}}_{H_1}[e^{\ell_t}] = 1.864$ on failures, $7.2\times$ separation), $\hat{\mathbb{E}}_{H_0}[e^{\ell_t} \mid S_{t-1} \le 0] = 0.163$ (range $0.141$--$0.189$), and $96.4\%$ of unseen nominal steps satisfy $\ell_t < 0$ ($89.8\%$--$99.6\%$), while dropping $\mathcal{L}_{\text{mass}} + \mathcal{L}_{\text{prefix}}$ (\mbox{i.e.,} $\mathcal{L}_{\text{BCE}}^{\text{end}}$ only) worsens $\hat{\mathbb{E}}_{H_0}[e^{\ell_t}]$ by ${\sim}1.7\times$ ($0.233 \to 0.394$ on \mbox{LIBERO-Plus} \mbox{Faster-WAM}; $0.388 \to 0.673$ on \mbox{VLABench-10}). On the rare shifted nominal steps that do cross $S_{t-1} > 0$, recurrent state inertia yields $\hat{\mathbb{E}}_{H_0}[e^{\ell_t} \mid S_{t-1} > 0] = 1.924 > 1$, confirming that \cref{eq:app_cond_super} does not hold uniformly post-crossing. Accordingly, we do \emph{not} rely on Remark~\ref{rem:sr_motivation} for runtime false-alarm guarantees; instead, $\mathcal{L}_{\text{mass}} + \mathcal{L}_{\text{prefix}}$ empirically maintains strong pre-alarm contraction ($85.5\%$ of nominal development peaks below $S_t < 0$; Figure~\ref{fig:ablation_floor}), while practical runtime \texttt{FPR} is controlled via inner-LOTO threshold calibration (\texttt{floor0} / \texttt{np20+youden}) and optional $k$-step persistence (Appendix~\ref{app:persist}).

\section{Calibration Details and Closed-Loop RUA Takeover Protocol}
\label{app:rua}

\subsection{Inner Leave-One-Task-Group-Out Calibration}
\label{app:loto}

For each outer cross-validation fold, let $\mathcal{T}_{\text{dev}}$ denote the seen development task groups (8 tasks in LIBERO/LIBERO-Plus/VLABench; 40 tasks grouped into $K=8$ blocks of 5 tasks in RoboTwin~2.0). We partition $\mathcal{T}_{\text{dev}}$ into $K = 8$ disjoint task blocks $\{\mathcal{B}_1, \dots, \mathcal{B}_K\}$. For each $k \in \{1, \dots, K\}$, an inner \mbox{ReSET} model is trained solely on $\mathcal{T}_{\text{dev}} \setminus \mathcal{B}_k$ using identical hyperparameters and evaluated on the held-out block $\mathcal{B}_k$ to record episode peak scores $M_i = \max_{1 \le t \le T_i} S_{i,t}$. Every calibration episode is therefore scored by a model that never saw its task during training.

\paragraph{Task-Equal-Weighted Finite-Sample Quantile (\texttt{floor0}).}
To prevent tasks with more successful rollouts from dominating the threshold, each held-out successful episode $i$ in task group $g(i)$ receives weight $w_i \propto 1 / |S_{g(i)}|$ normalized so $\sum_{i \in S_{\text{cal}}} w_i = 1$. Ordering the held-out successful peaks $M_{(1)} \le \dots \le M_{(N_S)}$, we take the finite-sample conservative quantile $q^{\text{cal}}_{1-\alpha}$ at cumulative weight $\lceil (1-\alpha)(N_S + 1) \rceil / N_S$ (with $\alpha = 0.20$) and apply the neutral floor $h_{\text{floor0}} = \max(q^{\text{cal}}_{1-\alpha}, 0)$.

\paragraph{Positive--Negative Low-FPR Operating Point (\texttt{np20+youden}).}
Let $\mathcal H$ contain $q^{\text{cal}}_{0.80}$ and all inner peaks at least this large. At each $h\in\mathcal H$ we compute $B(h)$, the mean of task-weighted specificity on successes and pooled recall on failures, using a strict crossing $M_i>h$. We take the midpoint of the extreme candidates within one percentage point of the best balanced accuracy.
\begin{equation}
  \mathcal H^*=\{h\in\mathcal H:B(h)\ge\max_{u\in\mathcal H}B(u)-0.01\},\qquad
  h_{\text{np20}}=\tfrac12\big(\min\mathcal H^*+\max\mathcal H^*\big).
\end{equation}
The selected midpoint need not itself be a maximizing candidate. We calibrate $h$ from inner cross-fitted predictions, then train one \mbox{ReSET} model per outer fold on all of $\mathcal{T}_{\text{dev}}$ and apply the fixed threshold to $\mathcal{T}_{\text{unseen}}$.

\subsection{\mbox{ReSET-RUA} Architecture and Mid-Episode Takeover Design}
\label{app:rua_protocol}

\cref{alg:reset} in the main text summarizes our \mbox{ReSET-RUA} closed-loop system integrating frozen $\pi_{\text{VLA}}$, \mbox{ReSET}, and an upper-level recovery agent built on \textbf{Fast-RUA} \citep{guo2026fastrua}. Each episode permits at most one bounded takeover so that single-intervention recovery is isolated cleanly.

\paragraph{Base Perception--Action Stack (Built on Fast-RUA).}
We build our recovery agent directly on the unprivileged Fast-RUA runtime \citep{guo2026fastrua}: a VLM interacts iteratively with a stateful Python workspace that exposes (i) 3D visual grounding over the current $512{\times}512$ external and wrist RGB views via local metric depth estimation and SAM3 segmentation (\texttt{pixel\_world} queries), and (ii) Cartesian end-effector and gripper motion primitives (\texttt{goto}, \texttt{move}, gripper open/close, and \texttt{home}). No privileged simulator object poses, ground-truth grasp flags, or task-completion predicates are ever exposed to the agent; only the simulator itself declares episode success.

\paragraph{Mid-Episode Takeover Extensions.}
Whereas vanilla Fast-RUA operates from a known reset state ($t{=}0$), intercepting a frozen VLA mid-rollout introduces partial progress, arbitrary wrist tilt, unknown grasp status, and a tight remaining step horizon. We extend Fast-RUA with four lightweight handoff modules:
\begin{enumerate}
  \setlength{\itemsep}{2pt}
  \setlength{\parskip}{0pt}
  \item \textbf{Pre-Execution Gate \& Temporal History Context:} Upon the first alarm $S_t > h$ at physics step $s = 5(t-1)$, the pending VLA action chunk $a_t$ is discarded rather than executed. Alongside the current $512{\times}512$ dual views, the task card attaches up to three historical $256{\times}256$ dual-camera pairs sampled at offsets $-60$, $-30$, and $-10$ physics steps (each annotated with gripper finger gap in mm), enabling the VLM to identify already-completed subgoals, verify whether an object is currently held, and diagnose stalled or oscillating VLA behavior.
  \item \textbf{Exact Takeover-Pose Preservation:} Mid-episode handoffs occur at arbitrary tilted orientations rather than a vertical home pose. Our host wrapper extracts exact continuous $(\text{pitch}, \text{yaw}, \text{roll})$ angles directly from the live takeover TCP rotation matrix (recomputing via continuous $\operatorname{atan2}$ whenever upstream rounding error exceeds $0.025^\circ$, verified $<0.03^\circ$), binds the task card's start pose to the live takeover pose, and preserves omitted orientation axes across subsequent \texttt{goto} calls to avoid abrupt wrist reorientation that could drop a held object.
  \item \textbf{Per-Link Tactile Contact Feedback:} Because mid-episode grasp state is visually ambiguous under occlusion, each Python tool execution appends a structured proprioceptive receipt (\texttt{robot.state().contacts}) listing active zero-distance geometric contacts ($\text{dist} \le 0$) across five gripper link groups (\texttt{left\_pad}, \texttt{right\_pad}, \texttt{left\_finger}, \texttt{right\_finger}, \texttt{palm}) mapped to parent object bodies (independent of task predicates), together with live finger gap (mm) and step index.
  \item \textbf{Shared-Budget Gate, False-Alarm Triage, and Clean VLA Handback:} The takeover session operates strictly inside the remaining shared episode budget ($520 - s$ physical steps, $\le 45$ VLM turns, and at most $20$ sliding context images with low-detail compaction beyond $14$). The handback tool \texttt{finish(status, summary)} enforces \texttt{status="continue\_vla"} \emph{only} prior to any physical motion (zero-motion false-alarm triage) and \texttt{status="unresolved"} if further intervention risks progress; otherwise the agent proceeds until the simulator declares completion or hits a budget cap. Whenever control returns before completion, frozen $\pi_{\text{VLA}}$ resets its episode state and resumes $5$-step chunked replanning from the exact post-takeover simulator state (reusing the archived pending chunk $a_t$ verbatim when zero RUA steps were taken, guaranteeing bit-identical preservation of unperturbed rollouts).
\end{enumerate}

\paragraph{Latency Isolation and Paired Audit.}
During closed-loop evaluation, physical simulation pauses while awaiting VLM API replies (deducting \texttt{api\_wait\_s} from active execution timers while logging per-request token usage and wall time). Every baseline and \mbox{ReSET} arm forks from the bit-identical MuJoCo state ($\max|\Delta\text{state}| \le 10^{-8}$) at its own first alarm, with deduplicated branch execution whenever two triggers coincide on the same scene and step.

\section{Experimental Design, Drift Diagnostics, and Complete Results}
\label{app:full_results}

\subsection{Experimental Design, Baselines, and Evaluation Metrics}
\label{app:exp_design}

\begingroup
\setlength{\parskip}{3pt}
\setlength{\abovedisplayskip}{5pt}
\setlength{\belowdisplayskip}{5pt}
\paragraph{Benchmarks and Nested Unseen-Task Protocol.}
Table~\ref{tab:app_datasets} details all seven frozen VLA evaluation cohorts (20,500 unique rollouts across 150 task--policy pairs). Nominal success rates span $42.4\%$ (\mbox{VLABench-10}) to $94.7\%$ (\mbox{Fast-WAM} on \mbox{LIBERO-10}), and median episode lengths span 6--53 decision steps for successes versus 21--104 for failures. Every cohort is evaluated under an identical 5-fold outer $\times$ 8-fold inner leave-one-task-group-out (LOTO) protocol with zero task overlap between training, calibration, and outer testing. Each outer fold holds out $20\%$ of tasks ($2/10$ on \mbox{LIBERO} and \mbox{VLABench}; $10/50$ on \mbox{RoboTwin-50}), so every episode across all 20,500 rollouts is scored exactly once by a full-development detector that never observed its task during training or calibration. All methods train strictly on binary trajectory outcomes over frozen final-denoise action-chunk latents, without step-level onset annotations.

\paragraph{Detector Architectures and Training Details.}
All detectors share identical outer/inner task splits and frozen latent banks:
\begingroup
\small
\begin{itemize}
  \setlength{\itemsep}{2pt}
  \setlength{\parskip}{0pt}
  \item \textbf{\mbox{ReSET} (Ours)}: Shared linear token projection $W \in \mathbb{R}^{8 \times 1024}$ over prefix-standardized (first 12 steps) ordered chunk latents $Z_t \in \mathbb{R}^{H \times 1024}$, three-branch relative features $x_t \in \mathbb{R}^{24H}$, single-layer causal LSTM (width $8H$, i.e., $256$ for $H{=}32$ and $80$ for $H{=}10$), and bounded log-evidence $\ell_t = 2\tanh(u_t)$. Trained for $300$ epochs with AdamW ($\text{lr}=5\times 10^{-4}$, weight decay $0.1$, class-balanced batch size $64$, regularization weight $\lambda = 0.1$) using length-normalized SR logits $q_t = S_t - \log t$, and deployed with stationary $S_t = \log R_t$ and inner-LOTO scalar thresholds (\texttt{floor0} at $\alpha=0.20$; \texttt{np20+youden}).
  \item \textbf{Hide-and-Seek (HnS)} \citep{park2026hns}: 256-unit LSTM over mean-pooled chunk latents trained with inter- and intra-trajectory contrastive losses (intra weight $0.005$ and intra margin $0.5$ on \mbox{LIBERO}/\mbox{RoboTwin}; benchmark-tuned intra weight $0.1$ and intra margin $0.2$ on \mbox{VLABench} following Table~8 of \citet{park2026hns}, whereas \mbox{ReSET} keeps identical hyperparameters across all seven cohorts; 50-epoch warmup, AdamW $\text{lr}=5\times 10^{-4}$, weight decay $0.1$, batch size $64$, $300$ epochs), calibrated via functional conformal prediction (FCP) averaged over $\alpha \in \{0.15, 0.20, 0.25\}$.
  \item \textbf{Step-BCE}: Identical 256-unit LSTM and mean-pooled chunk latents trained with uniform step-level binary cross-entropy (AdamW $\text{lr}=5\times 10^{-4}$, weight decay $0.1$, batch size $64$, $300$ epochs), calibrated via FCP over $\alpha \in \{0.15, 0.20, 0.25\}$.
  \item \textbf{SAFE-MLP \& SAFE-LSTM} \citep{gu2025safe}: Operating on first-horizon final-denoise tokens following SAFE's Table~10 protocol ($1{,}000$ epochs, batch size $512$, weight decay $10^{-3}$). \mbox{SAFE-MLP} uses a 2-layer 256-unit ReLU MLP ($\text{lr}=3\times 10^{-5}$) with irreversible cumulative sigmoid scores $s_t = \sum_{\tau \le t}\sigma(u_\tau)$; \mbox{SAFE-LSTM} uses a 256-unit LSTM ($\text{lr}=10^{-3}$) with uniform step-level BCE and sigmoid risk scores. Both use SAFE's functional conformal band averaged over $\alpha \in \{0.15, 0.20, 0.25\}$.
  \item \textbf{Cosine $k$-NN} \citep{sun2022knn}: Non-parametric contrastive OOD monitor ($k=10$) over $\ell_2$-normalized mean-pooled step embeddings from seen development rollouts, scoring $s_t = d_{\cos}(h_t;\mathcal{H}_{\text{succ}}) - d_{\cos}(h_t;\mathcal{H}_{\text{fail}})$ as in \citet{park2026hns}, calibrated via FCP over $\alpha \in \{0.15, 0.20, 0.25\}$.
\end{itemize}
\endgroup

For each outer fold, all functional bands use the same 30/70 split of successful inner cross-fitted rollouts, seeded by the fold index. We pool first alarms across outer folds separately for each $\alpha$, then average each metric over the three levels within each cohort.

\paragraph{Evaluation Metrics.}
Let $N_F$ and $N_S$ count failed and successful unseen-task rollouts, respectively. We use only the first alarm $\tau_i\in\{1,\dots,T_i\}$ in each rollout. An alarm on a failure is a true positive (TP), and an alarm on a success is a false positive (FP). A silent rollout contributes a false negative (FN) on failure or a true negative (TN) on success.
\[
  \texttt{FPR}=\frac{\mathrm{FP}}{N_S},\qquad
  \texttt{wACC}=\frac{\mathrm{TP}+\mathrm{TN}}{N_F+N_S},\qquad
  \texttt{bACC}=\frac12\left(\frac{\mathrm{TP}}{N_F}+\frac{\mathrm{TN}}{N_S}\right).
\]
Early recall (\texttt{ER}) counts failures detected before their final decision. Time-weighted accuracy (\texttt{TWA}) weights each detected failure by the fraction of the rollout remaining at the first alarm.
\begin{equation}
  \texttt{ER}=\frac{1}{N_F}\sum_{i\in\mathrm{TP}}\mathbf{1}\{\tau_i<T_i\},\qquad
  \texttt{TWA}=\frac12\left(\frac{1}{N_F}\sum_{i\in\mathrm{TP}}\left(1-\frac{\tau_i}{T_i}\right)+\frac{\mathrm{TN}}{N_S}\right).
\end{equation}

\paragraph{Length-controlled ranking.}
Failures often run to the horizon cap while successes can end early. We evaluate two AUROCs to reduce the effect of duration on ranking.
\begingroup
\small
\begin{itemize}
  \setlength{\itemsep}{1pt}
  \item \textbf{Fixed prefix (\texttt{Eq-12}).} We retain rollouts active at decision 12 ($T_i\ge12$) and rank them by the peak score $\max_{1\le t\le12}S_{i,t}$. This fixes the observation window across tasks.
  \item \textbf{Task-specific horizon (\texttt{Eq-min}).} Following SAFE's length-control diagnostic, we use the shortest rollout length $T_{\min}(g)=\min_{i\in g}T_i$ in each unseen task $g$. We rank rollouts by $S_{i,T_{\min}(g)}$ at that shared decision, retaining every rollout in the task.
\end{itemize}
\endgroup

\endgroup

\begingroup
\setlength{\intextsep}{11pt}
\begin{table}[!ht]
  \centering
  \renewcommand{\arraystretch}{1.22}
  \caption{Summary of the seven frozen VLA evaluation cohorts (20,500 unique rollouts, 150 task--policy pairs). All splits hold out $20\%$ of tasks per outer fold with $K=8$ inner LOTO calibration blocks.}
  \label{tab:app_datasets}
  \vspace{2pt}
  \small
  \setlength{\tabcolsep}{5.0pt}
  \begin{tabular}{@{}llccccccccc@{}}
    \toprule
    \textbf{Suite} & \textbf{Policy} & \textbf{Episodes} & \textbf{Tasks (Dev/Test)} & \textbf{Succ.\ Rate} & \textbf{$H$} & \textbf{Replan} & \textbf{Med.\ $T_{\text{succ}}$} & \textbf{Med.\ $T_{\text{fail}}$} & \textbf{Max $T$} \\
    \midrule
    LIBERO-Plus & Fast-WAM   & 2,000 & 10 (8/2)   & 43.3\% & 32 & 10 & 27 & 70  & 70  \\
    LIBERO-Plus & Faster-WAM & 2,000 & 10 (8/2)   & 69.4\% & 32 & 10 & 25 & 70  & 70  \\
    LIBERO-10   & $\pi_{0.5}$& 2,000 & 10 (8/2)   & 77.0\% & 10 & 5  & 53 & 104 & 104 \\
    LIBERO-10   & Fast-WAM   & 4,000 & 10 (8/2)   & 94.7\% & 32 & 10 & 24 & 70  & 70  \\
    RoboTwin-50 & $\pi_{0.5}$& 5,000 & 50 (40/10) & 42.7\% & 32 & 24 & 7  & 21  & 71  \\
    RoboTwin-50 & Fast-WAM   & 5,000 & 50 (40/10) & 92.1\% & 32 & 24 & 6  & 30  & 71  \\
    VLABench-10 & $\pi_{0.5}$& 500   & 10 (8/2)   & 42.4\% & 10 & 5  & 20 & 40  & 60  \\
    \bottomrule
  \end{tabular}
\end{table}

\subsection{Rollout-Length False-Alarm Drift Diagnostics}
\label{app:length_drift}

\noindent\begin{minipage}{\linewidth}
  \captionsetup{type=figure}
  \begin{minipage}[c]{0.52\linewidth}
  \normalsize
  Figure~\ref{fig:length_drift} complements \cref{sec:main_comp} by partitioning all 14,528 unseen-task successful rollouts into per-dataset duration quartiles (\texttt{Q1} shortest $25\%$ to \texttt{Q4} longest $25\%$) and averaging empirical \texttt{FPR} across all seven cohorts. Because irreversible non-negative sums accumulate residual step risk over time, \mbox{SAFE-MLP} closely tracks a pure elapsed-step clock ($s_t = t$), surging $+58.6$\,pp from $8.6\%$ on \texttt{Q1} to $67.2\%$ on \texttt{Q4} (vs.\ $70.1\%$ for the step clock). Under self-resetting SR recursion, \mbox{ReSET} (\texttt{floor0}) cuts \texttt{Q4} false alarms by $40.0$\,pp to $27.2\%$ ($13.4$\,pp below \mbox{Hide-and-Seek}'s $40.6\%$), while \mbox{ReSET} (\texttt{np20+youden}) achieves the strictly lowest \texttt{FPR} in every single quartile (\texttt{Q1} $1.1\%$, \texttt{Q2} $2.1\%$, \texttt{Q3} $3.9\%$, \texttt{Q4} $16.7\%$).
  \end{minipage}\hfill
  \begin{minipage}[c]{0.455\linewidth}
    \includegraphics[width=\linewidth]{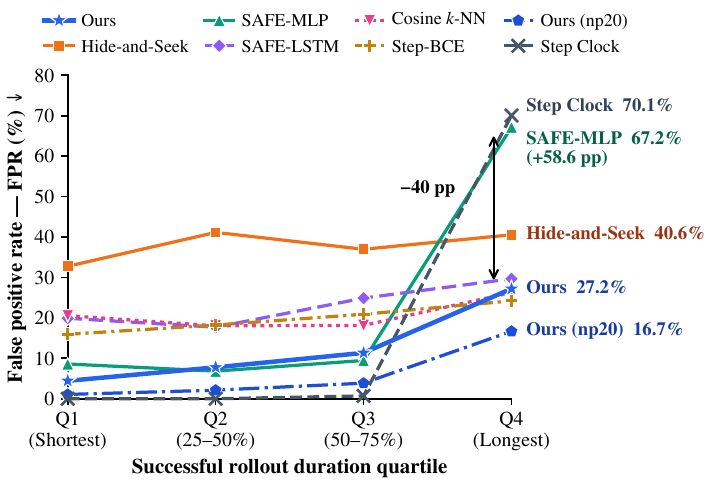}
  \end{minipage}
  \caption{Empirical \texttt{FPR} across successful rollout duration quartiles (14,528 unseen-task successes, seven-cohort mean, $\alpha=0.20$). \mbox{SAFE-MLP}'s monotonic sum spikes on \texttt{Q4} like a pure step clock, while \mbox{ReSET} shows a smaller increase.}
  \label{fig:length_drift}
\end{minipage}\par

\subsection{Loss Components, Recurrent Memory, and Deployment Scores}
\label{app:ablations}

Table~\ref{tab:app_loss_ablation} details the per-cohort loss-component ablation summarized in \cref{fig:ablation_loss,fig:ablation_floor} under identical 5$\times$8 nested LOTO splits (\texttt{floor0} at $\alpha=0.20$). We also compare continuous LSTM state and the stationary score $\log R_t$ against two alternatives on 2,000 unseen Fast-WAM LIBERO-Plus rollouts. The first uses an eight-step rolling window (\texttt{rolling8}). The second retains $-\log t$ at deployment. At $w=12$, accuracy is $69.7\%$ for ReSET versus $65.9\%$ and $64.9\%$ for the alternatives, with FPRs of $19.9\%$, $36.7\%$ and $29.4\%$, respectively. At $w=50$, the corresponding accuracies are $86.3\%$, $83.5\%$ and $83.3\%$, with FPRs of $15.8\%$, $20.7\%$ and $22.8\%$.

\begin{table}[!ht]
  \centering
  \caption{Per-cohort loss-component ablation under default \texttt{floor0} ($\alpha=0.20$). \texttt{tTP}: mean true-positive alarm step ($\downarrow$); $S_t{>}0$: fraction of successful rollouts crossing neutral evidence; \texttt{Med.}: median successful rollout peak.}
  \label{tab:app_loss_ablation}
  \vspace{-1pt}
  \footnotesize
  \renewcommand{\arraystretch}{1.04}
  \setlength{\aboverulesep}{1.0pt}
  \setlength{\belowrulesep}{1.0pt}
  \setlength{\tabcolsep}{4.8pt}
  \begin{tabular}{@{}llcccccccc@{}}
    \toprule
    \textbf{Cohort} & \textbf{Variant} & \textbf{FPR $\downarrow$} & \textbf{bACC $\uparrow$} & \textbf{TWA $\uparrow$} & \textbf{ER $\uparrow$} & \textbf{tTP $\downarrow$} & \textbf{Eq-12 $\uparrow$} & \textbf{Eq-min $\uparrow$} & \textbf{$S_t{>}0$ (Med.)} \\
    \midrule
    \multirow{5}{*}{\shortstack[l]{\textbf{LIBERO-Plus}\\{\scriptsize (Faster-WAM, 2,000)}}}
      & \cellcolor{resetrow}\textbf{\mbox{ReSET} (Full)} & \cellcolor{resetrow}17.6 & \cellcolor{resetrow}89.8 & \cellcolor{resetrow}\textbf{79.5} & \cellcolor{resetrow}\textbf{97.2} & \cellcolor{resetrow}14.9 & \cellcolor{resetrow}\textbf{88.1} & \cellcolor{resetrow}\textbf{91.3} & \cellcolor{resetrow}17.6\% ($-1.23$) \\
      & w/o $\mathcal{L}_{\text{mass}}$   & 16.9 & 88.4 & 75.3 & 93.8 & 19.5 & 86.3 & 89.7 & 17.9\% ($-1.39$) \\
      & w/o $\mathcal{L}_{\text{prefix}}$ & 21.5 & 87.1 & 77.7 & 95.8 & \textbf{13.8} & 82.9 & 89.2 & 58.1\% ($+0.22$) \\
      & w/o $-\log t$                     & \textbf{4.9} & \textbf{93.5} & 72.3 & 91.8 & 32.4 & 75.7 & 90.2 & \phantom{0}4.9\% ($-1.85$) \\
      & $\mathcal{L}_{\text{BCE}}^{\text{end}}$ only & 19.5 & 88.1 & 74.3 & 95.6 & 20.1 & 79.1 & 90.0 & 68.8\% ($+0.47$) \\
    \midrule
    \multirow{5}{*}{\shortstack[l]{\textbf{VLABench-10}\\{\scriptsize ($\pi_{0.5}$, 500)}}}
      & \cellcolor{resetrow}\textbf{\mbox{ReSET} (Full)} & \cellcolor{resetrow}14.6 & \cellcolor{resetrow}83.7 & \cellcolor{resetrow}59.6 & \cellcolor{resetrow}80.2 & \cellcolor{resetrow}21.9 & \cellcolor{resetrow}49.0 & \cellcolor{resetrow}\textbf{72.7} & \cellcolor{resetrow}26.9\% ($-1.28$) \\
      & w/o $\mathcal{L}_{\text{mass}}$   & 14.6 & 83.7 & 59.2 & 79.9 & 22.4 & 50.1 & 72.5 & 27.8\% ($-1.36$) \\
      & w/o $\mathcal{L}_{\text{prefix}}$ & 11.3 & \textbf{86.9} & 61.4 & \textbf{81.6} & 22.3 & \textbf{62.1} & 72.3 & 88.2\% ($+0.81$) \\
      & w/o $-\log t$                     & 14.2 & 80.9 & 58.8 & 74.3 & 21.7 & 46.5 & 68.3 & 15.6\% ($-1.83$) \\
      & $\mathcal{L}_{\text{BCE}}^{\text{end}}$ only & \textbf{10.8} & 81.9 & \textbf{61.5} & 72.6 & \textbf{20.5} & 60.2 & 67.5 & 100.0\% ($+1.55$) \\
    \bottomrule
  \end{tabular}
\end{table}

\endgroup
\clearpage
\begingroup
\setlength{\intextsep}{6pt}
\subsection{Complete Seven-Cohort Per-Dataset Results}
\label{app:libero_results}

\begin{figure}[!ht]
  \centering
  \includegraphics[width=0.95\textwidth]{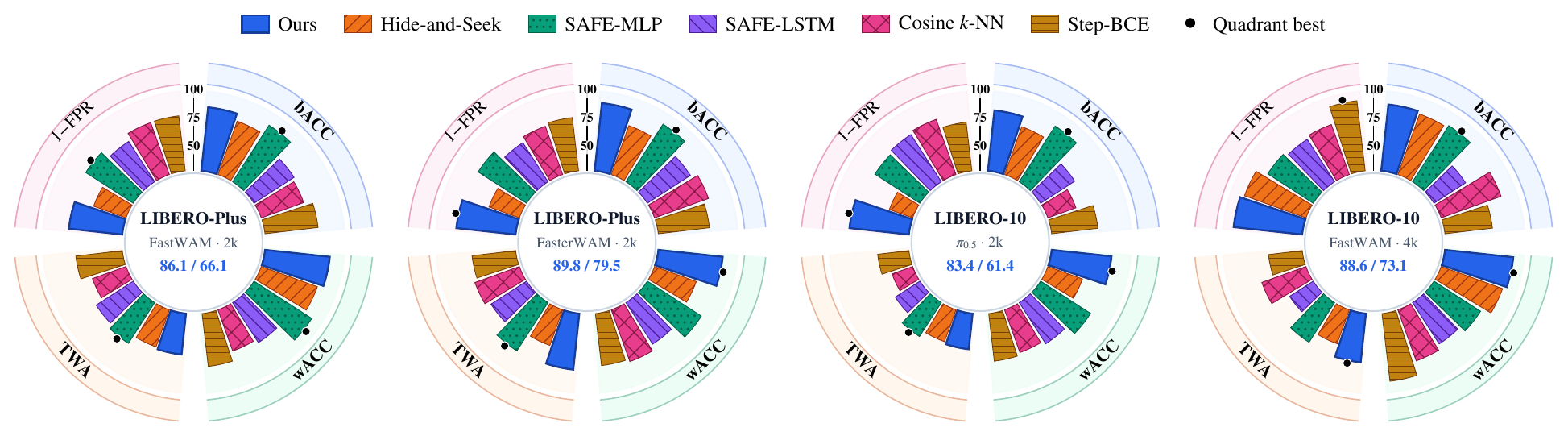}
  \caption{Results on the four LIBERO cohorts using the same metrics and radial scale (30--100\%) as \cref{fig:main_rings}. Center labels give ReSET (\texttt{floor0}) \texttt{bACC}/\texttt{TWA}. Table~\ref{tab:app_all_results} gives all seven cohorts.}
  \label{fig:app_libero_rings}
\end{figure}

\begin{table}[!ht]
  \centering
  \caption{Unseen-task detection (\%, 20,500 rollouts). \textbf{Bold} marks the best value per metric within each cohort.}
  \label{tab:app_all_results}
  \vspace{-1pt}
  \footnotesize
  \renewcommand{\arraystretch}{0.80}
  \setlength{\aboverulesep}{0.9pt}
  \setlength{\belowrulesep}{0.9pt}
  \setlength{\tabcolsep}{5.2pt}
  \begin{tabular}{@{}llccccccc@{}}
    \toprule
    \textbf{Cohort} & \textbf{Method} & \textbf{FPR $\downarrow$} & \textbf{wACC $\uparrow$} & \textbf{bACC $\uparrow$} & \textbf{TWA $\uparrow$} & \textbf{ER $\uparrow$} & \textbf{Eq-12 $\uparrow$} & \textbf{Eq-min $\uparrow$} \\
    \midrule
    \multirow{7}{*}{\shortstack[l]{\textbf{RoboTwin-50}\\{\scriptsize ($\pi_{0.5}$, 5,000)}}}
      & Cosine $k$-NN & 17.6 & 72.1 & 73.4 & 64.5 & 63.9 & 72.4 & 76.2 \\
      & Step-BCE      & 17.9 & 78.5 & 79.0 & 69.6 & 75.7 & 81.2 & 81.3 \\
      & SAFE-LSTM     & 17.9 & 92.2 & 90.9 & \textbf{77.4} & 99.7 & 83.9 & \textbf{85.8} \\
      & SAFE-MLP      & 30.1 & 87.1 & 84.9 & 61.2 & \textbf{100.0} & 61.6 & 67.0 \\
      & Hide-and-Seek & 43.7 & 80.9 & 77.8 & 59.3 & 99.0 & 79.8 & 74.3 \\
      & \cellcolor{resetrow}\textbf{\mbox{ReSET} (\texttt{floor0})} & \cellcolor{resetrow}5.8 & \cellcolor{resetrow}97.2 & \cellcolor{resetrow}96.8 & \cellcolor{resetrow}75.5 & \cellcolor{resetrow}99.3 & \cellcolor{resetrow}\textbf{86.1} & \cellcolor{resetrow}80.7 \\
      & \cellcolor{resetrow}\textbf{\mbox{ReSET} (\texttt{np20+youden})} & \cellcolor{resetrow}\textbf{1.9} & \cellcolor{resetrow}\textbf{97.3} & \cellcolor{resetrow}\textbf{97.4} & \cellcolor{resetrow}69.3 & \cellcolor{resetrow}95.8 & \cellcolor{resetrow}\textbf{86.1} & \cellcolor{resetrow}80.7 \\
    \midrule
    \multirow{7}{*}{\shortstack[l]{\textbf{RoboTwin-50}\\{\scriptsize (Fast-WAM, 5,000)}}}
      & Cosine $k$-NN & 17.6 & 82.0 & 80.0 & 66.1 & 77.5 & 66.3 & 67.1 \\
      & Step-BCE      & 19.1 & 80.8 & 80.7 & 65.6 & 79.6 & 59.4 & 60.7 \\
      & SAFE-LSTM     & 24.5 & 76.4 & 81.6 & 65.4 & 86.3 & 59.9 & 62.3 \\
      & SAFE-MLP      & 24.1 & 77.8 & 88.0 & 64.0 & \textbf{100.0} & 51.1 & 62.1 \\
      & Hide-and-Seek & 31.1 & 71.1 & 83.2 & 63.3 & 97.5 & 80.9 & 63.3 \\
      & \cellcolor{resetrow}\textbf{\mbox{ReSET} (\texttt{floor0})} & \cellcolor{resetrow}1.3 & \cellcolor{resetrow}\textbf{98.4} & \cellcolor{resetrow}\textbf{96.8} & \cellcolor{resetrow}\textbf{71.7} & \cellcolor{resetrow}94.2 & \cellcolor{resetrow}\textbf{83.9} & \cellcolor{resetrow}\textbf{67.6} \\
      & \cellcolor{resetrow}\textbf{\mbox{ReSET} (\texttt{np20+youden})} & \cellcolor{resetrow}\textbf{1.2} & \cellcolor{resetrow}\textbf{98.4} & \cellcolor{resetrow}96.6 & \cellcolor{resetrow}71.4 & \cellcolor{resetrow}93.9 & \cellcolor{resetrow}\textbf{83.9} & \cellcolor{resetrow}\textbf{67.6} \\
    \midrule
    \multirow{7}{*}{\shortstack[l]{\textbf{VLABench-10}\\{\scriptsize ($\pi_{0.5}$, 500)}}}
      & Cosine $k$-NN & 24.8 & 77.0 & 76.8 & 57.0 & 77.2 & 51.8 & 68.2 \\
      & Step-BCE      & 26.1 & 39.9 & 44.4 & 44.0 & 14.9 & 47.2 & 55.4 \\
      & SAFE-LSTM     & 19.5 & 44.6 & 49.3 & 48.4 & 18.2 & 47.0 & 52.5 \\
      & SAFE-MLP      & 24.4 & 76.6 & 76.5 & 45.7 & 75.9 & \textbf{51.9} & 55.4 \\
      & Hide-and-Seek & 44.0 & 69.7 & 67.9 & 50.8 & 79.5 & 49.8 & 68.2 \\
      & \cellcolor{resetrow}\textbf{\mbox{ReSET} (\texttt{floor0})} & \cellcolor{resetrow}14.6 & \cellcolor{resetrow}83.4 & \cellcolor{resetrow}83.7 & \cellcolor{resetrow}\textbf{59.6} & \cellcolor{resetrow}\textbf{80.2} & \cellcolor{resetrow}49.0 & \cellcolor{resetrow}\textbf{72.7} \\
      & \cellcolor{resetrow}\textbf{\mbox{ReSET} (\texttt{np20+youden})} & \cellcolor{resetrow}\textbf{12.3} & \cellcolor{resetrow}\textbf{83.8} & \cellcolor{resetrow}\textbf{84.3} & \cellcolor{resetrow}59.4 & \cellcolor{resetrow}79.2 & \cellcolor{resetrow}49.0 & \cellcolor{resetrow}\textbf{72.7} \\
    \midrule
    \multirow{7}{*}{\shortstack[l]{\textbf{LIBERO-Plus}\\{\scriptsize (Fast-WAM, 2,000)}}}
      & Cosine $k$-NN & 21.5 & 68.5 & 69.7 & 61.4 & 60.6 & 77.5 & 74.7 \\
      & Step-BCE      & 21.3 & 76.8 & 77.0 & 71.2 & 75.3 & \textbf{82.2} & 84.6 \\
      & SAFE-LSTM     & 27.8 & 71.9 & 71.9 & 68.9 & 71.7 & 80.5 & 85.7 \\
      & SAFE-MLP      & 20.2 & 90.5 & 89.2 & \textbf{72.7} & 98.6 & 81.7 & \textbf{88.1} \\
      & Hide-and-Seek & 39.7 & 82.5 & 79.9 & 64.6 & \textbf{99.5} & 72.2 & 81.4 \\
      & \cellcolor{resetrow}\textbf{\mbox{ReSET} (\texttt{floor0})} & \cellcolor{resetrow}22.8 & \cellcolor{resetrow}87.3 & \cellcolor{resetrow}86.1 & \cellcolor{resetrow}66.1 & \cellcolor{resetrow}94.9 & \cellcolor{resetrow}73.4 & \cellcolor{resetrow}82.4 \\
      & \cellcolor{resetrow}\textbf{\mbox{ReSET} (\texttt{np20+youden})} & \cellcolor{resetrow}\textbf{10.3} & \cellcolor{resetrow}\textbf{90.8} & \cellcolor{resetrow}\textbf{90.6} & \cellcolor{resetrow}66.9 & \cellcolor{resetrow}91.2 & \cellcolor{resetrow}73.4 & \cellcolor{resetrow}82.4 \\
    \midrule
    \multirow{7}{*}{\shortstack[l]{\textbf{LIBERO-Plus}\\{\scriptsize (Faster-WAM, 2,000)}}}
      & Cosine $k$-NN & 24.9 & 78.4 & 80.5 & 71.6 & 85.7 & 83.9 & 86.1 \\
      & Step-BCE      & 22.9 & 76.0 & 75.4 & 68.6 & 73.6 & 74.6 & 84.4 \\
      & SAFE-LSTM     & 29.1 & 73.5 & 75.1 & 67.3 & 79.3 & 79.0 & 84.7 \\
      & SAFE-MLP      & 19.2 & 86.6 & 90.3 & \textbf{80.6} & \textbf{99.8} & \textbf{88.9} & \textbf{91.6} \\
      & Hide-and-Seek & 41.6 & 69.0 & 75.8 & 63.3 & 93.1 & 79.0 & 82.1 \\
      & \cellcolor{resetrow}\textbf{\mbox{ReSET} (\texttt{floor0})} & \cellcolor{resetrow}17.6 & \cellcolor{resetrow}87.0 & \cellcolor{resetrow}89.8 & \cellcolor{resetrow}79.5 & \cellcolor{resetrow}97.2 & \cellcolor{resetrow}88.1 & \cellcolor{resetrow}91.3 \\
      & \cellcolor{resetrow}\textbf{\mbox{ReSET} (\texttt{np20+youden})} & \cellcolor{resetrow}\textbf{7.5} & \cellcolor{resetrow}\textbf{92.2} & \cellcolor{resetrow}\textbf{92.0} & \cellcolor{resetrow}76.8 & \cellcolor{resetrow}91.3 & \cellcolor{resetrow}88.1 & \cellcolor{resetrow}91.3 \\
    \midrule
    \multirow{7}{*}{\shortstack[l]{\textbf{LIBERO-10}\\{\scriptsize ($\pi_{0.5}$, 2,000)}}}
      & Cosine $k$-NN & 18.4 & 69.9 & 56.2 & 49.3 & 30.2 & 44.9 & 63.2 \\
      & Step-BCE      & 27.0 & 72.1 & 71.0 & 57.7 & 68.8 & \textbf{48.1} & 69.2 \\
      & SAFE-LSTM     & 20.6 & 73.1 & 65.7 & 55.8 & 51.6 & 40.0 & 71.3 \\
      & SAFE-MLP      & 22.8 & 82.3 & \textbf{88.4} & \textbf{65.5} & \textbf{99.6} & 47.4 & 76.1 \\
      & Hide-and-Seek & 48.2 & 62.3 & 74.7 & 59.8 & 97.6 & 41.7 & \textbf{80.6} \\
      & \cellcolor{resetrow}\textbf{\mbox{ReSET} (\texttt{floor0})} & \cellcolor{resetrow}17.4 & \cellcolor{resetrow}83.0 & \cellcolor{resetrow}83.4 & \cellcolor{resetrow}61.4 & \cellcolor{resetrow}84.1 & \cellcolor{resetrow}45.8 & \cellcolor{resetrow}78.0 \\
      & \cellcolor{resetrow}\textbf{\mbox{ReSET} (\texttt{np20+youden})} & \cellcolor{resetrow}\textbf{4.6} & \cellcolor{resetrow}\textbf{89.9} & \cellcolor{resetrow}83.5 & \cellcolor{resetrow}62.0 & \cellcolor{resetrow}70.9 & \cellcolor{resetrow}45.8 & \cellcolor{resetrow}78.0 \\
    \midrule
    \multirow{7}{*}{\shortstack[l]{\textbf{LIBERO-10}\\{\scriptsize (Fast-WAM, 4,000)}}}
      & Cosine $k$-NN & 23.3 & 77.7 & 86.0 & 71.3 & 95.3 & 60.1 & 69.4 \\
      & Step-BCE      & 7.9  & 89.9 & 72.1 & 59.9 & 51.1 & 60.7 & 74.4 \\
      & SAFE-LSTM     & 25.5 & 73.3 & 63.1 & 54.6 & 51.4 & 52.3 & 67.8 \\
      & SAFE-MLP      & 22.3 & 78.8 & \textbf{88.8} & 71.6 & \textbf{100.0} & \textbf{61.3} & \textbf{76.2} \\
      & Hide-and-Seek & 12.5 & 87.4 & 86.5 & 61.7 & 83.6 & 56.4 & 64.3 \\
      & \cellcolor{resetrow}\textbf{\mbox{ReSET} (\texttt{floor0})} & \cellcolor{resetrow}9.3 & \cellcolor{resetrow}90.5 & \cellcolor{resetrow}88.6 & \cellcolor{resetrow}\textbf{73.1} & \cellcolor{resetrow}85.5 & \cellcolor{resetrow}60.2 & \cellcolor{resetrow}66.7 \\
      & \cellcolor{resetrow}\textbf{\mbox{ReSET} (\texttt{np20+youden})} & \cellcolor{resetrow}\textbf{3.7} & \cellcolor{resetrow}\textbf{95.5} & \cellcolor{resetrow}88.6 & \cellcolor{resetrow}67.4 & \cellcolor{resetrow}80.8 & \cellcolor{resetrow}60.2 & \cellcolor{resetrow}66.7 \\
    \bottomrule
  \end{tabular}
\end{table}

\clearpage
\endgroup
\clearpage
\section{Matched-Calibration Analysis and Alarm Timing}
\label{app:matched}

\subsection{Decoupling Detector Quality from Calibration}
In Table~\ref{tab:main_results}, each method is evaluated under its published calibration rule (\mbox{ReSET} with inner-LOTO scalar thresholds vs.\ baselines with functional conformal bands). To separate the contribution of our ordered-relative SR detector from our stationary scalar calibration, we replay frozen outer-fold scores across all 35 folds (20,500 rollouts, seven cohorts weighted equally) under identical deployable calibration rules for \mbox{ReSET} and \mbox{Hide-and-Seek} (HnS). Every scalar threshold is fitted strictly on out-of-fold development scores from the eight inner task splits, with zero access to unseen test labels.

\begin{table}[!ht]
\centering
\vspace{-4pt}
\caption{Matched-calibration controls across all seven cohorts (20,500 rollouts). Each pair reports \mbox{ReSET} / \mbox{Hide-and-Seek} (HnS) in percent. \texttt{Det12} is the fraction of \emph{all} failures detected by decision 12 (counting misses as zero). $\Delta$\texttt{TWA} is computed from unrounded seven-cohort means in percentage points.}
\label{tab:matched}
\small\renewcommand{\arraystretch}{1.06}
\begin{tabular}{@{}lrrrrr@{}}
\toprule
Calibration rule & FPR $\downarrow$ & bACC $\uparrow$ & Det12 $\uparrow$ & TWA $\uparrow$ & $\Delta$TWA \\
\midrule
\rowcolor{resetrow}
Default (\mbox{ReSET} \texttt{floor0} vs.\ HnS FCP) & 12.69 / 37.27 & 89.30 / 77.95 & 27.76 / 41.58 & 69.56 / 60.38 & $+9.18$ \\
\midrule
Matched FCP ($\alpha \in \{0.15, 0.20, 0.25\}$) & 24.28 / 37.27 & 83.61 / 77.95 & 43.50 / 41.58 & 67.77 / 60.38 & $+7.39$ \\
Matched Scalar (unfloored, $\alpha=0.20$) & 20.36 / 30.00 & 86.40 / 82.88 & 37.93 / 39.77 & 68.70 / 64.47 & $+4.23$ \\
\rowcolor{resetrow}
Matched Floored (neutral floor, $\alpha=0.20$) & 12.69 / \phantom{0}4.79 & 89.30 / 91.15 & 27.76 / \phantom{0}9.91 & 69.56 / 65.04 & $+4.52$ \\
Matched \texttt{np20} (low-FPR, both classes) & \phantom{0}5.93 / \phantom{0}4.26 & 90.42 / 92.28 & 17.43 / 11.35 & 67.58 / 66.32 & $+1.27$ \\
\bottomrule
\end{tabular}
\end{table}

Table~\ref{tab:matched} demonstrates that both components of \mbox{ReSET} contribute substantial, complementary gains:
\begin{itemize}
  \setlength{\itemsep}{2pt}
  \setlength{\parskip}{0pt}
  \item \textbf{Calibration generality.} Replacing HnS's functional conformal bands with our task-weighted scalar LOTO calibration and neutral floor ($0.5$ in probability space for HnS, matching $0$ in log-SR space for \mbox{ReSET}) lifts HnS itself by $+4.66$\,pp in \texttt{TWA} ($60.38\% \to 65.04\%$), confirming that eliminating time-indexed conformal bands is a broadly useful methodological improvement.
  \item \textbf{Detector advantage under matched calibration.} Holding calibration strictly identical, \mbox{ReSET} leads HnS in \texttt{TWA} under every deployable rule: $+7.39$\,pp under canonical FCP (improving \texttt{FPR} by $-12.99$\,pp, \texttt{bACC} by $+5.66$\,pp, and \texttt{Det12} by $+1.92$\,pp simultaneously), $+4.23$\,pp under unfloored $20\%$ scalar calibration ($-9.63$\,pp \texttt{FPR}, $+3.52$\,pp \texttt{bACC}), $+4.52$\,pp under neutral-floored scalar calibration, and $+1.27$\,pp under \texttt{np20}. Crucially, under neutral-floored calibration HnS becomes overly late: its mean true-positive alarm step lags by $10.4$ decisions ($34.9$ vs.\ $24.5$ for \mbox{ReSET}) and its early detection collapses to $9.91\%$ vs.\ $27.76\%$ ($2.8\times$ advantage for \mbox{ReSET}). Under \texttt{np20}, \mbox{ReSET} likewise catches $1.54\times$ more failures by step 12 ($17.43\%$ vs.\ $11.35\%$) and alarms $3.7$ steps earlier ($30.2$ vs.\ $33.9$).
\end{itemize}

\subsection{Separating False Alarms from Timely Detection}
Let $\tau_i$ be the first alarm in a rollout of length $T_i$. The timely failure contribution $C = \frac{1}{N_F}\sum_{i\in\mathrm{TP}}(1 - \tau_i / T_i)$ rewards the fraction of the rollout remaining at detection (counting misses and final-step alarms as zero), giving the exact identity $\mathrm{TWA} = \tfrac{1}{2}(\mathrm{TNR} + C)$ with $\mathrm{TNR} = 1 - \mathrm{FPR}$.

\begin{table}[!ht]
\centering
\vspace{-4pt}
\caption{Exact decomposition of seven-cohort mean \texttt{TWA} (\%) into specificity (\texttt{TNR}) and timely failure credit ($C$).}
\label{tab:credit}
\small\renewcommand{\arraystretch}{1.04}
\begin{tabular}{@{}llrrr@{}}
\toprule
Setting & Detector & TNR $\uparrow$ & Failure credit $C$ $\uparrow$ & TWA $\uparrow$ \\
\midrule
\rowcolor{resetrow}
Default & \mbox{ReSET} (\texttt{floor0}) & 87.31 & 51.81 & 69.56 \\
Default & HnS (FCP) & 62.73 & 58.03 & 60.38 \\
\midrule
\rowcolor{resetrow}
Matched FCP & \mbox{ReSET} (FCP) & 75.72 & 59.81 & 67.77 \\
Matched FCP & HnS (FCP) & 62.73 & 58.03 & 60.38 \\
\midrule
\rowcolor{resetrow}
Matched Floored & \mbox{ReSET} (\texttt{floor0}) & 87.31 & 51.81 & 69.56 \\
Matched Floored & HnS (\texttt{floor0.5}) & 95.21 & 34.87 & 65.04 \\
\bottomrule
\end{tabular}
\end{table}

Table~\ref{tab:credit} clarifies how \mbox{ReSET} wins across regimes: under matched FCP, \mbox{ReSET} simultaneously improves both specificity ($+12.99$\,pp \texttt{TNR}) and timely failure credit ($+1.78$\,pp $C$); under matched neutral-floored LOTO, \mbox{ReSET} delivers $+16.94$\,pp higher timely failure credit ($51.81\%$ vs.\ $34.87\%$), confirming that its sequential accumulation detects failures much earlier before they become unrecoverable.

\clearpage
\subsection{Timeliness at Matched Realized False-Positive Rates}
\label{app:matched_fpr}
A common calibration rule can yield different outer-fold false-alarm rates. For example, the default operating points for \mbox{ReSET} and HnS yield $12.69\%$ and $37.27\%$ \texttt{FPR}, respectively. To separate detector ranking dynamics from threshold transferability, we use the 16 inner-LOTO quantiles in \cref{fig:pareto} ($\alpha\in[0.005,0.50]$). For each cohort and detector, we pool the five outer folds and linearly interpolate metrics at realized \texttt{FPR} targets of $5\%$, $10\%$, $15\%$ and $20\%$ before averaging over cohorts. All 42 original curves bracket every target. Because equalizing realized unseen-task \texttt{FPR} uses outer test outcomes unavailable at runtime, Table~\ref{tab:matched_fpr} is strictly a retrospective diagnostic rather than a deployable operating rule; practical deployment must rely on label-free calibration rules (Table~\ref{tab:matched}). Appendix~\ref{app:bootstrap} describes how we maintain the same targets when resampling tasks.

\begin{table}[!ht]
\centering
\vspace{-2pt}
\caption{Detection timeliness at matched realized \texttt{FPR} across all seven cohorts (20,500 rollouts, seven-cohort macro mean in percent; \texttt{tTP} in decision steps). \textbf{Bold} marks the best unconditional metric (\texttt{TWA}, $C$, \texttt{ER}, \texttt{Det@12}, \texttt{Det@20}) within each \texttt{FPR} slice. \texttt{tTP} is conditional on true positives (``---'' indicates zero true positives on \mbox{VLABench-10} at that \texttt{FPR}) and is directly comparable only among high-recall detectors.}
\label{tab:matched_fpr}
\footnotesize
\renewcommand{\arraystretch}{0.96}
\setlength{\tabcolsep}{5.2pt}
\begin{tabular}{@{}llcccccc@{}}
\toprule
\textbf{Matched FPR} & \textbf{Method} & \textbf{TWA $\uparrow$} & \textbf{Credit $C$ $\uparrow$} & \textbf{ER $\uparrow$} & \textbf{Det@12 $\uparrow$} & \textbf{Det@20 $\uparrow$} & \textbf{tTP $\downarrow$} \\
\midrule
\multirow{6}{*}{\textbf{5\% FPR}}
  & \cellcolor{resetrow}\textbf{\mbox{ReSET} (Ours)} & \cellcolor{resetrow}\textbf{67.96} & \cellcolor{resetrow}\textbf{40.92} & \cellcolor{resetrow}\textbf{82.74} & \cellcolor{resetrow}\textbf{23.18} & \cellcolor{resetrow}\textbf{35.85} & \cellcolor{resetrow}31.6 \\
  & Hide-and-Seek & 66.35 & 37.70 & 81.96 & 17.97 & 31.97 & 32.8 \\
  & SAFE-MLP      & 60.95 & 26.89 & 80.01 & \phantom{0}0.00 & \phantom{0}9.42 & 40.7 \\
  & SAFE-LSTM     & 59.49 & 23.98 & 42.68 & 18.07 & 27.16 & --- \\
  & Step-BCE      & 61.37 & 27.74 & 51.51 & 17.37 & 27.21 & 29.5 \\
  & Cosine $k$-NN & 59.37 & 23.75 & 40.43 & 11.53 & 17.84 & 24.1 \\
\midrule
\multirow{6}{*}{\textbf{10\% FPR}}
  & \cellcolor{resetrow}\textbf{\mbox{ReSET} (Ours)} & \cellcolor{resetrow}\textbf{69.22} & \cellcolor{resetrow}\textbf{48.45} & \cellcolor{resetrow}87.82 & \cellcolor{resetrow}\textbf{28.92} & \cellcolor{resetrow}\textbf{44.22} & \cellcolor{resetrow}27.6 \\
  & Hide-and-Seek & 68.68 & 47.37 & \textbf{90.60} & 25.83 & 42.43 & 28.5 \\
  & SAFE-MLP      & 62.76 & 35.52 & 88.40 & \phantom{0}0.00 & 22.39 & 34.8 \\
  & SAFE-LSTM     & 61.78 & 33.55 & 53.66 & 26.25 & 35.15 & --- \\
  & Step-BCE      & 62.82 & 35.64 & 60.05 & 25.06 & 36.44 & 25.5 \\
  & Cosine $k$-NN & 61.52 & 33.04 & 53.86 & 18.45 & 30.48 & 20.9 \\
\midrule
\multirow{6}{*}{\textbf{15\% FPR}}
  & \cellcolor{resetrow}\textbf{\mbox{ReSET} (Ours)} & \cellcolor{resetrow}\textbf{69.40} & \cellcolor{resetrow}\textbf{53.81} & \cellcolor{resetrow}90.97 & \cellcolor{resetrow}33.08 & \cellcolor{resetrow}\textbf{51.28} & \cellcolor{resetrow}24.8 \\
  & Hide-and-Seek & 68.14 & 51.28 & 92.58 & 29.55 & 47.11 & 26.4 \\
  & SAFE-MLP      & 64.41 & 43.83 & \textbf{94.42} & \phantom{0}0.16 & 31.64 & 29.7 \\
  & SAFE-LSTM     & 63.00 & 40.99 & 61.64 & \textbf{33.10} & 42.98 & 20.4 \\
  & Step-BCE      & 63.68 & 42.36 & 66.66 & 32.74 & 43.24 & 23.3 \\
  & Cosine $k$-NN & 62.61 & 40.21 & 64.25 & 24.92 & 39.44 & 22.0 \\
\midrule
\multirow{6}{*}{\textbf{20\% FPR}}
  & \cellcolor{resetrow}\textbf{\mbox{ReSET} (Ours)} & \cellcolor{resetrow}\textbf{68.79} & \cellcolor{resetrow}\textbf{57.58} & \cellcolor{resetrow}92.67 & \cellcolor{resetrow}36.52 & \cellcolor{resetrow}\textbf{55.93} & \cellcolor{resetrow}22.8 \\
  & Hide-and-Seek & 67.11 & 54.21 & 93.92 & 32.87 & 50.51 & 24.7 \\
  & SAFE-MLP      & 64.55 & 49.09 & \textbf{96.42} & \phantom{0}8.22 & 40.17 & 27.0 \\
  & SAFE-LSTM     & 63.04 & 46.08 & 66.27 & 38.29 & 48.00 & 18.8 \\
  & Step-BCE      & 63.75 & 47.50 & 70.70 & \textbf{38.40} & 48.71 & 20.9 \\
  & Cosine $k$-NN & 63.71 & 47.41 & 74.24 & 30.78 & 47.11 & 22.2 \\
\bottomrule
\end{tabular}
\end{table}

Table~\ref{tab:matched_fpr} clarifies the default operating-point trade-off along the deployable inner-LOTO quantile sweep. Once realized false alarms are equalized along these deployable curves, \mbox{ReSET} achieves the strictly highest horizon-normalized timely failure credit $C$ (and \texttt{TWA}) and highest \texttt{Det@20} across all six baseline families at every tested \texttt{FPR} slice ($5\%$, $10\%$, $15\%$, and $20\%$). Compared directly against \mbox{Hide-and-Seek} under this sweep, \mbox{ReSET} improves $C$ by $+1.08$ to $+3.37$\,pp, raises \texttt{Det@20} by $+1.79$ to $+5.42$\,pp (and \texttt{Det@12} by $+3.09$ to $+5.21$\,pp), and triggers alarms $0.9$ to $2.0$ decision steps earlier on true positives. Because fixed-step cutoffs such as \texttt{Det@12} correspond to very different episode fractions across replanning strides ($5$ vs.\ $24$ physics steps) and are sensitive to per-fold vs.\ pooled threshold matching, we treat horizon-normalized credit $C$ (and \texttt{TWA}) as the primary measure of timely detection advantage. Compared against \mbox{SAFE-MLP}, whose monotonic accumulator must wait for cumulative drift to cross a high threshold under tight \texttt{FPR} budgets (\texttt{Det@12} $=0.0\%$--$8.2\%$), \mbox{ReSET} delivers $+8.49$ to $+14.03$\,pp higher timely credit $C$, $+15.8$ to $+26.4$\,pp higher \texttt{Det@20}, and $4.2$ to $9.1$ steps earlier true-positive alarms. Instantaneous baselines (\mbox{Step-BCE}, \mbox{SAFE-LSTM}, \mbox{Cosine $k$-NN}) exhibit lower conditional \texttt{tTP} (and slightly higher \texttt{Det@12} for \mbox{Step-BCE}/\mbox{SAFE-LSTM} at $20\%$ \texttt{FPR}) only because they miss $26\%$--$60\%$ of failures (\texttt{ER} $40.4\%$--$74.2\%$ vs.\ $82.7\%$--$92.7\%$ for \mbox{ReSET}), resulting in $10.1$ to $17.2$\,pp lower unconditional timely failure credit $C$.

\clearpage
\subsection{Task-Level Stratified Cluster Bootstrap Uncertainty}
\label{app:bootstrap}
We draw $100{,}000$ paired task-cluster bootstrap samples (seed 2027). Within each cohort, we sample its original number of task--policy groups with replacement, keeping all rollouts from each selected group together. All detectors share the same sampled groups. We recompute pooled metrics within each cohort and average the seven cohorts equally. Models and inner calibration thresholds remain fixed throughout.

\paragraph{Matching realized FPR in each draw.} Resampling changes which false-alarm rates the original sweep covers. When a target falls outside that range, we extend the grid from 16 to 30 inner quantiles ($\alpha\in[0.001,0.995]$). If the target is still outside the range, we include the policy that never alarms or the policy that alarms at step one, as appropriate. We interpolate between the bracketing policies using the same weight for every metric, equivalent in expectation to randomizing once per rollout. Of 8.4 million matches (seven cohorts, three detectors, four targets and 100,000 draws), 1,168 ($0.014\%$) required an endpoint. Of these, 866 were for HnS on Fast-WAM \mbox{LIBERO-10} at $20\%$ \texttt{FPR}. Every draw satisfies $\Delta\texttt{FPR}=0$ and $\Delta\texttt{TWA}=\tfrac12\Delta C$ at each matched target.

\paragraph{Uncertainty at fixed operating points.} For \mbox{ReSET} with \texttt{floor0}, the estimates and $95\%$ percentile intervals are \texttt{TWA} $69.56\%$ $[66.94, 71.93]$, \texttt{bACC} $89.30\%$ $[86.20, 92.16]$, \texttt{wACC} $89.52\%$ $[86.65, 92.12]$, and \texttt{FPR} $12.69\%$ $[8.86, 17.60]$. With \texttt{np20+youden}, the corresponding results are \texttt{TWA} $67.58\%$ $[65.50, 69.81]$, \texttt{bACC} $90.42\%$ $[87.41, 93.44]$, \texttt{wACC} $92.55\%$ $[90.28, 94.54]$, and \texttt{FPR} $5.93\%$ $[3.99, 8.51]$.

\begin{table}[!ht]
\centering
\vspace{-5pt}
\caption{Paired differences (\mbox{ReSET} $-$ baseline, percentage points) across 150 task--policy groups, with $95\%$ percentile intervals from 100,000 stratified draws. \textbf{Bold} marks intervals excluding zero in \mbox{ReSET}'s favor. The $p$-values for $\Delta\texttt{TWA}$ use a two-sided bootstrap test. Fixed operating points reuse the first alarms from Tables~\ref{tab:main_results} and~\ref{tab:matched}.}
\label{tab:bootstrap}
\scriptsize
\renewcommand{\arraystretch}{0.95}
\setlength{\tabcolsep}{2.2pt}
\begin{tabular}{@{}lccccc@{}}
\toprule
\textbf{Contrast (\mbox{ReSET} $-$ Base)} & \textbf{$\Delta$TWA (95\% CI)} & \textbf{$p_{\text{TWA}}$} & \textbf{$\Delta$FPR (95\% CI)} & \textbf{$\Delta C$ (95\% CI)} & \textbf{$\Delta$Det@12 (95\% CI)} \\
\midrule
\multicolumn{6}{@{}l}{\textit{Canonical Comparisons (Table~\ref{tab:main_results}; \mbox{ReSET} \texttt{floor0} vs.\ published baselines)}} \\
vs.\ HnS (FCP)            & \textbf{$+9.18$ $[+5.29,+13.03]$} & $<.0001$ & \textbf{$-24.58$ $[-34.50,-14.52]$} & $-6.22$ $[-13.25,+0.63]$ & $-13.82$ $[-23.37,-4.22]$ \\
vs.\ SAFE-MLP (sFCP)      & \textbf{$+3.67$ $[+1.15,+6.48]$} & $.0046$ & \textbf{$-10.62$ $[-17.04,-4.37]$} & $-3.28$ $[-8.21,+1.99]$ & $-5.85$ $[-11.32,+0.15]$ \\
vs.\ SAFE-LSTM (sFCP)     & \textbf{$+7.00$ $[+3.82,+10.27]$} & $<.0001$ & \textbf{$-10.88$ $[-16.12,-5.42]$} & $+3.12$ $[-3.29,+9.69]$ & $-14.46$ $[-19.78,-9.30]$ \\
vs.\ Step-BCE (FCP)       & \textbf{$+7.19$ $[+3.93,+10.13]$} & $<.0001$ & \textbf{$-7.63$ $[-12.85,-2.15]$} & \textbf{$+6.75$ $[+0.21,+13.17]$} & $-7.31$ $[-13.60,-0.60]$ \\
vs.\ Cosine $k$-NN (FCP)  & \textbf{$+6.52$ $[+3.80,+9.03]$} & $<.0001$ & \textbf{$-8.48$ $[-13.72,-3.02]$} & \textbf{$+4.57$ $[+0.34,+8.44]$} & $-6.46$ $[-11.79,-1.66]$ \\
\midrule
\multicolumn{6}{@{}l}{\textit{Matched-Calibration Controls (Table~\ref{tab:matched}; \mbox{ReSET} vs.\ Hide-and-Seek)}} \\
Matched FCP ($3\alpha$)   & \textbf{$+7.39$ $[+2.94,+11.72]$} & $.0010$ & \textbf{$-12.99$ $[-24.10,-1.71]$} & $+1.78$ $[-5.48,+8.71]$ & $+1.92$ $[-8.19,+12.23]$ \\
Matched Scalar (20\%)     & \textbf{$+4.23$ $[+0.15,+8.05]$} & $.0418$ & $-9.63$ $[-19.22,+0.01]$ & $-1.17$ $[-7.08,+3.79]$ & $-1.84$ $[-9.26,+4.93]$ \\
Matched Floored (20\%)    & \textbf{$+4.52$ $[+2.40,+6.30]$} & $<.0001$ & $+7.90$ $[+4.39,+12.05]$ & \textbf{$+16.94$ $[+13.13,+20.01]$} & \textbf{$+17.85$ $[+13.47,+22.66]$} \\
Matched \texttt{np20}     & $+1.27$ $[-0.30,+2.66]$ & $.1093$ & $+1.67$ $[-0.27,+3.56]$ & \textbf{$+4.21$ $[+0.79,+7.23]$} & \textbf{$+6.09$ $[+2.33,+9.88]$} \\
\midrule
\multicolumn{6}{@{}l}{\textit{Matched Realized FPR Controls (Table~\ref{tab:matched_fpr}; $\Delta\texttt{FPR} \equiv 0$, $\Delta\texttt{TWA} = \tfrac{1}{2}\Delta C$)}} \\
5\% FPR: vs.\ HnS         & $+1.61$ $[-1.19,+3.53]$ & $.3110$ & $0.00$ & $+3.23$ $[-2.38,+7.05]$ & \textbf{$+5.21$ $[+0.35,+9.25]$} \\
10\% FPR: vs.\ HnS        & $+0.54$ $[-1.05,+3.52]$ & $.3025$ & $0.00$ & $+1.08$ $[-2.10,+7.05]$ & $+3.09$ $[-0.45,+8.59]$ \\
15\% FPR: vs.\ HnS        & $+1.26$ $[-0.87,+3.93]$ & $.2162$ & $0.00$ & $+2.52$ $[-1.75,+7.86]$ & $+3.53$ $[-0.95,+9.84]$ \\
20\% FPR: vs.\ HnS        & $+1.68$ $[-0.75,+4.41]$ & $.1663$ & $0.00$ & $+3.36$ $[-1.49,+8.82]$ & $+3.65$ $[-1.57,+11.35]$ \\
5\% FPR: vs.\ SAFE-MLP    & \textbf{$+7.02$ $[+4.68,+8.93]$} & $<.0001$ & $0.00$ & \textbf{$+14.03$ $[+9.36,+17.86]$} & \textbf{$+23.18$ $[+19.19,+27.67]$} \\
10\% FPR: vs.\ SAFE-MLP   & \textbf{$+6.46$ $[+4.31,+8.90]$} & $<.0001$ & $0.00$ & \textbf{$+12.92$ $[+8.61,+17.80]$} & \textbf{$+28.92$ $[+23.85,+34.11]$} \\
15\% FPR: vs.\ SAFE-MLP   & \textbf{$+4.99$ $[+3.25,+7.91]$} & $<.0001$ & $0.00$ & \textbf{$+9.98$ $[+6.51,+15.82]$} & \textbf{$+32.92$ $[+18.46,+38.13]$} \\
20\% FPR: vs.\ SAFE-MLP   & \textbf{$+4.24$ $[+2.54,+7.32]$} & $<.0001$ & $0.00$ & \textbf{$+8.48$ $[+5.09,+14.63]$} & \textbf{$+28.30$ $[+12.03,+39.12]$} \\
\bottomrule
\end{tabular}
\vspace{-6pt}
\end{table}

\paragraph{Canonical and matched calibration.} Under the default rules, \mbox{ReSET} improves \texttt{TWA} ($p\le 0.0046$), \texttt{FPR} ($p\le 0.0057$) and \texttt{wACC} ($p\le 0.0010$) over all five baselines. Against HnS, the \texttt{TWA} advantage persists under matched FCP ($p=0.0010$), unfloored scalar ($p=0.0418$) and floored scalar calibration ($p<0.0001$). Under \texttt{np20}, the interval for the $+1.27$\,pp \texttt{TWA} gain includes zero ($p=0.1093$). The gains in $C$ ($+4.21$\,pp, $p=0.0170$) and \texttt{Det@12} ($+6.09$\,pp, $p=0.0024$) remain positive across their respective intervals.

\paragraph{Matched realized FPR (retrospective diagnostic vs.\ deployable rules).} Against \mbox{SAFE-MLP}, all four targets yield positive intervals for $\Delta\texttt{TWA}$, $\Delta C$, $\Delta\texttt{Det@12}$ and $\Delta\texttt{Det@20}$ ($p<0.001$). Against HnS, the \texttt{TWA} point estimates favor \mbox{ReSET} at every target ($+0.54$ to $+1.68$\,pp), though all four intervals include zero ($p=0.166$--$0.311$); at $5\%$ \texttt{FPR}, \mbox{ReSET} detects $5.21$\,pp more failures by step 12 ($95\%$ CI $[+0.35,+9.25]$, $p=0.0351$), and at $20\%$ \texttt{FPR} the estimated gain by step 20 is $5.42$\,pp ($95\%$ CI $[-0.13,+12.93]$, $p=0.0556$). Crucially, aligning realized unseen-task \texttt{FPR} post hoc requires unseen test labels unavailable in real deployment, effectively granting baselines an oracle threshold correction that hides cross-task calibration shift. Under strictly deployable, label-free calibration rules---where thresholds are fixed solely from development tasks via inner-LOTO or FCP (top and middle blocks of Table~\ref{tab:bootstrap})---\mbox{ReSET} delivers statistically significant \texttt{TWA} gains over HnS ($+4.23$ to $+9.18$\,pp, $p \le 0.0418$) because its self-resetting score scale transfers stably to unseen tasks without test-time re-tuning.

\clearpage
\section{Online Score Dynamics, Persistence, and Recurrence Ablation}
\label{app:mechanism}

\subsection{Held-Out Score Trajectories}
\begin{figure}[!ht]
\centering
\includegraphics[width=.94\linewidth]{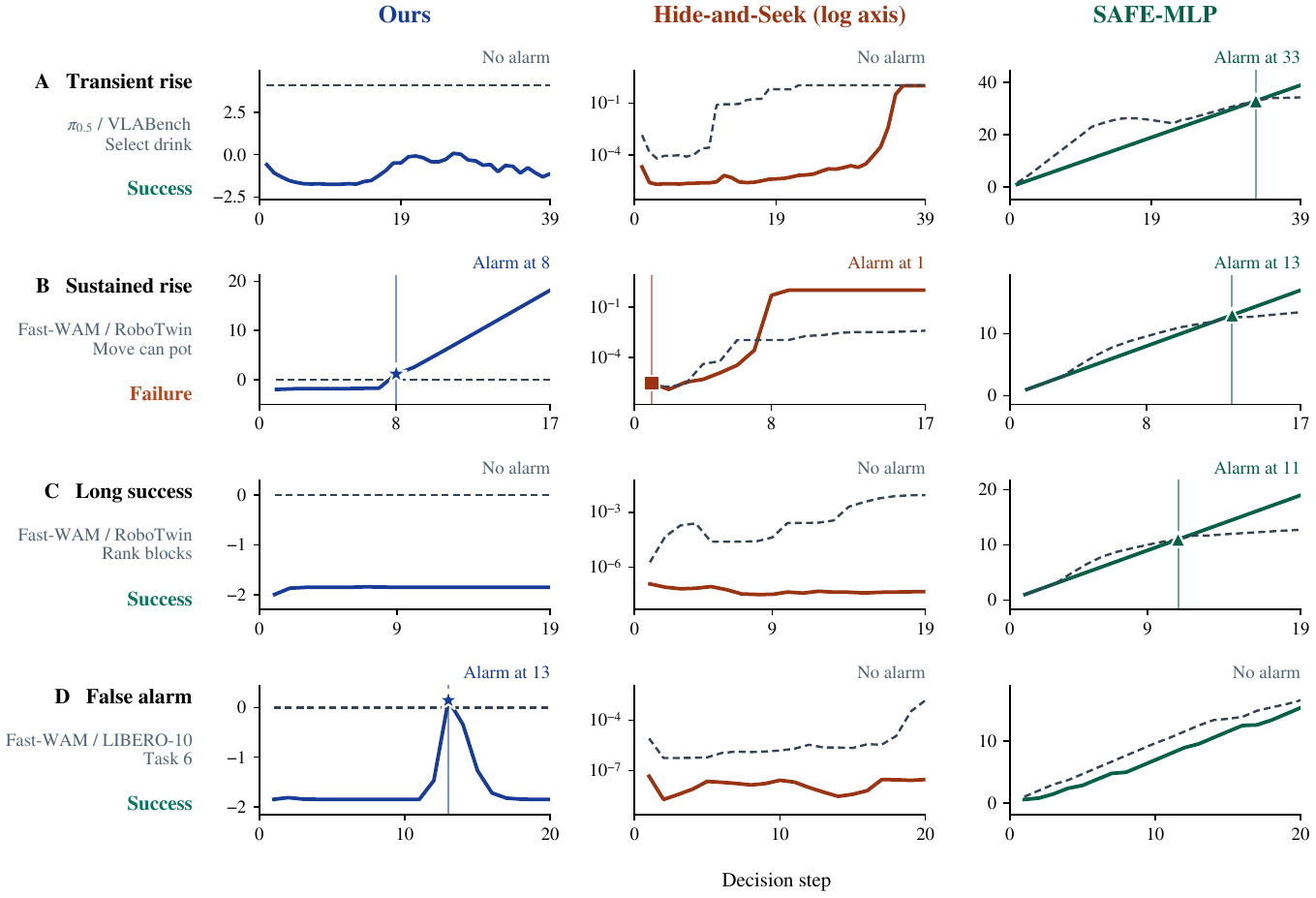}
\caption{Frozen outer-fold score trajectories on unseen tasks. Dashed curves show deployment thresholds and symbols mark first alarms (\mbox{ReSET}: $\log R_t$ with \texttt{floor0}; HnS and \mbox{SAFE-MLP}: canonical functional bands at $\alpha=0.20$; HnS scores on a logarithmic axis). Portions after an alarm show the original uninterrupted rollout.}
\label{fig:traces}
\end{figure}

Figure~\ref{fig:traces} compares frozen outer-fold score trajectories of \mbox{ReSET}, \mbox{Hide-and-Seek}, and \mbox{SAFE-MLP} on the same held-out unseen-task rollouts. Each panel illustrates one representative behavioral regime selected deterministically by median summary statistic from all held-out episodes of at least eight steps.

\begin{itemize}
  \setlength{\itemsep}{2pt}
  \setlength{\parskip}{0pt}
  \item \textbf{A. Transient evidence on a success:} Selected by median drop among $673$ unalarmed successes whose \mbox{ReSET} score rises and falls by at least one log unit. Negative increments decay \mbox{ReSET}'s score cleanly back toward baseline (Proposition~\ref{prop:forget}), whereas \mbox{SAFE-MLP}'s irreversible sum crosses its band at step 33 of 39.
  \item \textbf{B. Sustained evidence on a failure:} Selected by median $\tau/T$ among $2{,}809$ failures exhibiting sustained positive increments ($15$--$80\%$ of rollout). \mbox{ReSET} compounds positive log-evidence into an early alarm at step 8 of 17, five steps ahead of \mbox{SAFE-MLP} (step 13).
  \item \textbf{C. Long success without duration drift:} Selected by median duration among $2{,}016$ upper-quartile successes where \mbox{SAFE-MLP} false-alarms while \mbox{ReSET} remains silent. \mbox{SAFE-MLP} drifts across its threshold at step 11 of 19, while \mbox{ReSET} remains bounded below $h$.
  \item \textbf{D. Transient false-alarm crossing:} Selected by median $\tau/T$ among $634$ successes where \mbox{ReSET} briefly crosses $h$ and later declines below threshold. On this \mbox{LIBERO-10} episode, the isolated spike at step 13 of 20 motivates the consecutive-exceedance test below (and in closed-loop deployment is additionally triaged by RUA \texttt{continue\_vla}).
\end{itemize}

\subsection{Consecutive-Exceedance Confirmation for Low-FPR Deployment}
\label{app:persist}
To suppress isolated transient spikes such as Panel~D without retraining the probe, we evaluate requiring $k$ consecutive exceedances by thresholding $P_t^{(k)} = \min_{0 \le j < k} S_{t-j}$ ($t \ge k$), with \texttt{floor0} refitted on inner successful peaks of $P^{(k)}$. Alarm time is charged at the confirmation step, fully accounting for confirmation delay.

\begin{table}[!ht]
\centering
\vspace{-3pt}
\caption{Consecutive-exceedance confirmation (\%, seven-cohort mean). $C$ is the timely failure credit from Table~\ref{tab:credit}.}
\label{tab:persist}
\small\renewcommand{\arraystretch}{1.04}
\begin{tabular}{@{}lrrrrr@{}}
\toprule
Required steps $k$ & FPR $\downarrow$ & bACC $\uparrow$ & Det12 $\uparrow$ & $C$ $\uparrow$ & TWA $\uparrow$ \\
\midrule
\rowcolor{resetrow}1 & 12.69 & 89.30 & 27.76 & 51.81 & 69.56 \\
2 & 11.13 & 89.73 & 24.67 & 49.40 & 69.13 \\
3 & 9.75 & 90.23 & 21.18 & 47.13 & 68.69 \\
\bottomrule
\end{tabular}
\end{table}

Requiring $k=3$ consecutive exceedances lowers mean \texttt{FPR} by $2.94$\,pp ($12.69\% \to 9.75\%$) and improves \texttt{bACC} by $+0.93$\,pp ($89.30\% \to 90.23\%$) at zero parameter cost, offering a practical low-false-alarm operating knob alongside \texttt{np20+youden} and RUA visual triage. Because confirmation delays early alerts ($-6.58$\,pp \texttt{Det12}, $-0.87$\,pp \texttt{TWA}), we retain first crossing ($k=1$) as our default timeliness-oriented rule.

\subsection{Recurrence Mechanism Ablation: SR vs.\ Classical Sequential Accumulators}
\label{app:recurrence}
To isolate the contribution of the Shiryaev--Roberts (SR) recursion $S_t = \log(1 + e^{S_{t-1}}) + \ell_t = \operatorname{softplus}(S_{t-1}) + \ell_t$ from \mbox{ReSET}'s representation, backbone, loss, and calibration, we train nine alternative recurrence models end-to-end ($1{,}080$ outer and inner LOTO models across all arms and decay rates) under identical ordered three-branch relative features, continuous causal LSTM, bounded step increments $\ell_t = 2\tanh(u_t)$, training objective (\cref{eq:loss_bce,eq:loss_mass,eq:loss_prefix}), optimizer, epoch budget ($300$ epochs), and five-fold outer LOTO splits across three diverse cohorts spanning short-horizon bimanual manipulation (\mbox{RoboTwin-50} \mbox{Fast-WAM}, $50$ tasks, $5{,}000$ rollouts), perturbed manipulation (\mbox{LIBERO-Plus} \mbox{Fast-WAM}, $10$ tasks, $2{,}000$ rollouts), and long-horizon tasks (\mbox{VLABench-10} $\pi_{0.5}$, $10$ tasks, $500$ rollouts; $7{,}500$ outer-fold rollouts across $70$ unseen tasks in total). Every variant is supervised on zero-evidence-neutral logits ($q_t = S_t - \log t$ for SR; $q_t = S_t$ for all other recurrences whose neutral trajectory is already identically zero). Because classical hard-clipped Page \mbox{CUSUM} ($\max(0, S_{t-1}+\ell_t)$) cannot output negative logits for successful rollouts under terminal BCE, it is trained via the piecewise-linear pre-reset ablation of SR, $S_t^{\text{PL}} = \max(0, S_{t-1}^{\text{PL}}) + \ell_t$, and evaluated at inference under both standard Page clipping (\emph{CUSUM (Page)}) and its signed pre-reset readout (\emph{SR-PL / Signed-CUSUM}). For linear decay families (\mbox{EWMA} and \mbox{Leaky}), in addition to every fixed $\beta \in \{0.5, 0.8, 0.95\}$, we also evaluate \emph{inner-tuned $\beta$} variants that spend $3\times$ training compute to select $\beta$ per outer fold by maximizing inner $8$-fold LOTO \texttt{floor0} \texttt{TWA}. To compare recurrence dynamics free of threshold-calibration variance, Table~\ref{tab:recurrence} reports exact per-fold matched realized \texttt{FPR} at $5\%$, $10\%$, and $20\%$ (using tie-mixed episode-level stopping rules on held-out outer folds) alongside threshold-free equal-horizon ranking (\texttt{Eq-12}, \texttt{Eq-min}).

\begin{table}[!ht]
\centering
\caption{Controlled recurrence mechanism ablation across three cohorts ($7{,}500$ held-out rollouts, $70$ unseen tasks; three-cohort macro mean, \%). All variants share identical ordered relative features, causal LSTM, bounded increments $\ell_t = 2\tanh(u_t)$, training objective, and five-fold splits. \emph{SR-PL (Signed-CUSUM)} is the piecewise-linear pre-reset ablation of SR's smooth $\operatorname{softplus}(S_{t-1})+\ell_t$ update; \emph{inner-tuned $\beta$} selects $\beta \in \{0.5,0.8,0.95\}$ per outer fold via inner $8$-fold LOTO ($3\times$ compute). Matched-\texttt{FPR} slices align each outer fold's realized \texttt{FPR} exactly via episode-level tie mixing; \textbf{bold} marks the best value per column, and $^\dagger$/$^\ddagger$ indicate \mbox{ReSET} (SR) significantly outperforms the competitor in matched-\texttt{FPR} \texttt{TWA} at $p<0.05$ / $p<0.005$ ($10{,}000$-draw stratified task-cluster paired bootstrap across $70$ tasks).}
\label{tab:recurrence}
\footnotesize\renewcommand{\arraystretch}{1.02}\setlength{\tabcolsep}{3.0pt}
\begin{tabular}{@{}llrrrrrrrrr@{}}
\toprule
& & \multicolumn{3}{c}{Matched 5\% FPR} & \multicolumn{2}{c}{Matched 10\% FPR} & \multicolumn{2}{c}{Matched 20\% FPR} & \multicolumn{2}{c}{Equal-Horizon} \\
\cmidrule(lr){3-5}\cmidrule(lr){6-7}\cmidrule(lr){8-9}\cmidrule(l){10-11}
Recurrence & Update $S_t$ & TWA $\uparrow$ & bACC $\uparrow$ & Det12 $\uparrow$ & TWA $\uparrow$ & Det12 $\uparrow$ & TWA $\uparrow$ & Det12 $\uparrow$ & Eq-12 $\uparrow$ & Eq-min $\uparrow$ \\
\midrule
\rowcolor{resetrow}
\textbf{SR (\mbox{ReSET}, Ours)} & $\log(1+e^{S_{t-1}})+\ell_t$ & \textbf{68.03}\phantom{$^\ddagger$} & \textbf{91.18} & 24.07 & \textbf{69.18}\phantom{$^\ddagger$} & 29.81 & \textbf{69.35}\phantom{$^\ddagger$} & \textbf{42.36} & \textbf{68.73} & \textbf{74.19} \\
SR-PL (Signed) & $\max(0,S_{t-1})+\ell_t$ & 66.83\phantom{$^\ddagger$} & 89.22 & 24.11 & 69.11\phantom{$^\ddagger$} & \textbf{31.01} & 69.17\phantom{$^\ddagger$} & 41.61 & 66.02 & 73.82 \\
\midrule
CUSUM (Page) & $\max(0,S_{t-1}+\ell_t)$ & 63.96$^\ddagger$ & 87.79 & 16.35 & 65.59$^\ddagger$ & 19.73 & 65.23$^\ddagger$ & 28.83 & 59.64 & 60.34 \\
Direct LSTM & $\ell_t$ & 66.65\phantom{$^\ddagger$} & 88.20 & \textbf{25.93} & 67.87\phantom{$^\ddagger$} & 29.24 & 67.74\phantom{$^\ddagger$} & 36.64 & 65.61 & 69.69 \\
\midrule
EWMA ($\beta=0.5$) & $\beta S_{t-1}+(1-\beta)\ell_t$ & 65.07$^\ddagger$ & 86.48 & 21.88 & 66.18$^\ddagger$ & 24.98 & 65.73$^\ddagger$ & 31.35 & 65.57 & 63.91 \\
EWMA ($\beta=0.8$) & $\beta S_{t-1}+(1-\beta)\ell_t$ & 63.09$^\ddagger$ & 86.08 & 18.64 & 63.64$^\ddagger$ & 20.08 & 63.64$^\ddagger$ & 26.55 & 62.05 & 61.86 \\
EWMA ($\beta=0.95$) & $\beta S_{t-1}+(1-\beta)\ell_t$ & 58.26$^\ddagger$ & 80.23 & 6.90 & 59.41$^\ddagger$ & 10.50 & 59.70$^\ddagger$ & 13.63 & 58.60 & 61.41 \\
EWMA (tuned $\beta$) & inner-LOTO $\beta$ & 64.86$^\ddagger$ & 87.19 & 21.74 & 65.80$^\ddagger$ & 24.66 & 65.46$^\ddagger$ & 30.44 & 63.09 & 63.61 \\
\midrule
Leaky ($\beta=0.5$) & $\beta S_{t-1}+\ell_t$ & 65.57$^\ddagger$ & 87.35 & 20.81 & 66.44$^\ddagger$ & 23.92 & 66.76$^\ddagger$ & 36.79 & 67.03 & 64.58 \\
Leaky ($\beta=0.8$) & $\beta S_{t-1}+\ell_t$ & 64.92$^\ddagger$ & 87.99 & 17.59 & 66.86$^\dagger$ & 24.17 & 67.52\phantom{$^\ddagger$} & 35.78 & 61.15 & 64.86 \\
Leaky ($\beta=0.95$) & $\beta S_{t-1}+\ell_t$ & 63.66$^\ddagger$ & 88.21 & 14.25 & 65.56$^\ddagger$ & 20.21 & 66.01$^\ddagger$ & 32.87 & 62.77 & 67.36 \\
Leaky (tuned $\beta$) & inner-LOTO $\beta$ & 65.74$^\ddagger$ & 88.87 & 19.34 & 67.63\phantom{$^\ddagger$} & 24.75 & 67.45\phantom{$^\ddagger$} & 36.58 & 63.94 & 65.77 \\
\bottomrule
\end{tabular}
\end{table}

Table~\ref{tab:recurrence} establishes three mechanistic findings. First, with zero tunable decay hyperparameters, SR achieves the highest macro mean on all three matched-\texttt{FPR} \texttt{TWA} targets ($68.03\%$, $69.18\%$, $69.35\%$), strict $5\%$-\texttt{FPR} \texttt{bACC} ($91.18\%$), $20\%$-\texttt{FPR} \texttt{Det@12} ($42.36\%$), and both equal-horizon rankings (\texttt{Eq-12} $68.73\%$, \texttt{Eq-min} $74.19\%$). Second, separating classical hard-clipped \emph{CUSUM (Page)} from our piecewise-linear pre-reset ablation (\emph{SR-PL / Signed-CUSUM}) pinpoints the mechanism that drives performance: classical Page \mbox{CUSUM} clips negative evidence to zero, collapsing nominal trajectories onto a flat floor and losing $3.59$--$4.12$\,pp \texttt{TWA} ($p < 10^{-4}$ at all three \texttt{FPR} targets; $95\%$ CI $[+2.34,+5.69]$ at $5\%$ \texttt{FPR}) and $13.85$\,pp \texttt{Eq-min}. Retaining our signed pre-reset buffer while replacing SR's smooth $\operatorname{softplus}(S_{t-1})$ with piecewise-linear $\max(0, S_{t-1})$ (\emph{SR-PL}) recovers most of this gap and matches SR statistically at $10\%$--$20\%$ \texttt{FPR} ($+0.06$--$+0.17$\,pp), showing that a signed self-resetting buffer—rather than hard clipping or fixed exponential decay—is the decisive structural property; meanwhile, smooth SR uniquely preserves differentiable log-sum-exp suffix credit assignment (Proposition~\ref{prop:credit}) and retains a positive margin at strict $5\%$ \texttt{FPR} ($+1.21$\,pp \texttt{TWA}, $+1.96$\,pp \texttt{bACC}) and early prefix ranking ($+2.71$\,pp \texttt{Eq-12}). Removing accumulation altogether (\emph{Direct LSTM}, $S_t=\ell_t$) trails SR by $1.30$--$1.60$\,pp \texttt{TWA} ($p=0.057$--$0.121$), $-5.72$\,pp \texttt{Det@12} at $20\%$ \texttt{FPR}, and $-4.50$\,pp \texttt{Eq-min}. Third, linear decay filters (\mbox{EWMA} and \mbox{Leaky}) exhibit a fundamental cross-horizon trade-off: no fixed $\beta$ transfers across suites (at $10\%$ \texttt{FPR}, \mbox{Leaky} $\beta=0.8$ reaches $73.50\%$ on long-horizon \mbox{LIBERO-Plus} vs.\ SR $70.81\%$, but falls to $70.05\%$ on short-horizon $50$-task \mbox{RoboTwin-50} vs.\ SR $77.18\%$, $-7.13$\,pp). Even when inner $8$-fold LOTO selects $\beta$ adaptively per fold at $3\times$ training cost (\mbox{Leaky} chooses $\beta=0.5$ on $5/5$ \mbox{RoboTwin-50} folds vs.\ $\beta\in\{0.8,0.95\}$ on $5/5$ \mbox{VLABench-10} and $4/5$ \mbox{LIBERO-Plus} folds), zero-hyperparameter SR still outperforms \emph{EWMA (inner-tuned $\beta$)} by $+3.17$--$+3.89$\,pp \texttt{TWA} ($p < 10^{-4}$ at all three targets) and outperforms \emph{Leaky (inner-tuned $\beta$)} by $+2.29$\,pp at $5\%$ \texttt{FPR} ($p=0.0010$), $+1.54$--$+1.89$\,pp at $10\%$--$20\%$ \texttt{FPR} ($p \le 0.062$), $+4.73$--$+5.78$\,pp \texttt{Det@12}, $+4.79$\,pp \texttt{Eq-12}, and $+8.42$\,pp \texttt{Eq-min}.

\vspace{8pt}
\section{Action-Chunk Representation Studies}
\label{app:representation}

\subsection{Three-Branch Relative Input Ablation}
Equation~\ref{eq:relative} concatenates the current chunk embedding $h_t$, its global displacement from initialization $h_t - h_1$, and its local replanning change $h_t - h_{\max(1,t-1)}$. We isolate these branches in a controlled three-split study on \mbox{Fast-WAM} \mbox{LIBERO-Plus} (each split: 1,400 training episodes, a separate 200-episode calibration task, and 400 unseen test episodes; direct sigmoid peak calibrated on calibration successes at nominal $20\%$ \texttt{FPR} over eight decisions).

\begin{table}[!ht]
\centering
\vspace{-3pt}
\caption{Input-branch ablation on \mbox{Fast-WAM} \mbox{LIBERO-Plus} (\%, three-split means). Dropout masks the absolute branch for an entire training trajectory with probability $0.1$.}
\label{tab:branches}
\small\renewcommand{\arraystretch}{1.04}
\begin{tabular}{@{}lrrrr@{}}
\toprule
Input branches & Accuracy $\uparrow$ & FPR $\downarrow$ & Recall $\uparrow$ & AUROC $\uparrow$ \\
\midrule
\rowcolor{resetrow}All three branches & 73.83 & 27.26 & 73.83 & 78.41 \\
Without origin difference & 62.00 & 10.12 & 47.47 & 75.09 \\
Absolute only & 59.33 & 23.40 & 48.34 & 62.30 \\
Differences only & 57.58 & 26.29 & 38.35 & 58.55 \\
Absolute dropout ($10\%$) & 66.33 & 44.20 & 67.48 & 68.10 \\
\bottomrule
\end{tabular}
\end{table}

Table~\ref{tab:branches} confirms that \mbox{ReSET} relies critically on execution-time latent evolution rather than static appearance alone: dropping either the difference branches (\emph{Absolute only}) or the absolute branch (\emph{Differences only}) degrades AUROC by $16.11$--$19.86$\,pp ($78.41\% \to 62.30\%$ and $58.55\%$). Removing the global displacement branch $h_t - h_1$ alone costs $26.36$\,pp recall and $3.32$\,pp AUROC.

\subsection{Projection Width and Token-Ordering Study}
\label{app:width}
We compare five chunk representations across all five outer task folds on both \mbox{Fast-WAM} cohorts (\mbox{LIBERO-Plus} and \mbox{RoboTwin-50}), training each probe on the full development portion of each fold and reporting threshold-free equal-length AUROC (\texttt{Eq-8}, \texttt{Eq-12}, and within-task \texttt{Within-12}). \emph{Ordered} variants project each of the $H=32$ tokens from $1{,}024$ to $8$ or $32$ dimensions with a shared linear map; \emph{First-token} variants keep the raw first token alone or with both differences; \emph{Hybrid} appends a $128$-D projection of the first token to width-$8$ ordered features before taking differences.

\begin{table}[!ht]
\centering
\vspace{-3pt}
\caption{Chunk projection and ordering study on \mbox{Fast-WAM} cohorts (parameter counts in millions; all AUROCs in percent). \texttt{Eq-8} and \texttt{Eq-12} evaluate equal-length prefixes across tasks within each fold; \texttt{Within-12} restricts pairs to the same task.}
\label{tab:width}
\small\renewcommand{\arraystretch}{1.04}\setlength{\tabcolsep}{5pt}
\begin{tabular}{@{}lrrrrrrr@{}}
\toprule
& & \multicolumn{3}{c}{LIBERO-Plus} & \multicolumn{3}{c}{RoboTwin-50} \\
\cmidrule(lr){3-5}\cmidrule(l){6-8}
Input representation & Params & Eq-8 & Eq-12 & Within-12 & Eq-8 & Eq-12 & Within-12 \\
\midrule
\rowcolor{resetrow}Ordered 8 & 1.06 & 69.45 & 73.36 & 78.86 & 78.10 & 83.86 & 59.24 \\
First, absolute & 1.31 & 66.93 & 73.07 & 78.84 & 75.52 & 84.60 & 64.38 \\
First, relative & 3.41 & 69.02 & 76.82 & 78.25 & 72.62 & 76.86 & 57.58 \\
Ordered 32 & 3.44 & 62.24 & 66.92 & 75.50 & 71.95 & 78.28 & 58.45 \\
Hybrid & 1.58 & 65.64 & 68.49 & 75.84 & 70.94 & 77.68 & 60.14 \\
\bottomrule
\end{tabular}
\vspace{-6pt}
\end{table}

Increasing projection width from $8$ to $32$ more than triples parameter count ($1.06\text{M} \to 3.44\text{M}$) while hurting unseen-task generalization across every metric ($-6.44$\,pp \texttt{Eq-12} and $-7.21$\,pp \texttt{Eq-8} on \mbox{LIBERO-Plus}; $-5.58$\,pp \texttt{Eq-12} and $-6.15$\,pp \texttt{Eq-8} on \mbox{RoboTwin-50}). Our compact width-$8$ ordered representation achieves the smallest footprint ($1.06\text{M}$ parameters), the highest \texttt{Eq-8} on both cohorts ($69.45\%$ and $78.10\%$), and the highest \texttt{Within-12} on \mbox{LIBERO-Plus} ($78.86\%$).

\paragraph{Why both reference points matter.}
Let $d_t = h_t - h_{t-1}$ for $t \ge 2$. Exposing the cumulative displacement $h_t - h_1 = \sum_{j=2}^{t} d_j$ alongside the local step difference $d_t$ gives the causal LSTM direct access to both gradual drift (large $h_t - h_1$ with small per-step $d_t$) and sudden replanning reversals (large $d_t$ even when $h_t$ returns near $h_1$).

\subsection{Execution-Time Anomaly Emergence Within Tasks}
\label{app:exec_emergence}
To verify that \mbox{ReSET} detects anomalies emerging \emph{during execution} rather than memorizing static initial difficulty or task identity, we compare within-task AUROC at the initial decision ($t=1$) against the shared task horizon $t = T_{\min}(g) = \min_{i \in g} T_i$ across all 133 mixed-outcome unseen tasks spanning all seven cohorts (20,500 rollouts). Evaluating strictly inside each unseen task $g$ at $T_{\min}(g)$ simultaneously eliminates cross-task difficulty confounding, duration shortcuts (every episode in task $g$ is scored at the exact same elapsed step before any rollout terminates), and early-termination survivorship bias (retaining $100\%$ of rollouts in every eligible task).

\begin{table}[!ht]
\centering
\vspace{-5pt}
\caption{Within-task AUROC (\%) at initialization ($t=1$) versus the shared task horizon $T_{\min}(g)$ across all 133 mixed-outcome unseen tasks (frozen outer-fold scores). \mbox{ReSET} and HnS start at identical initial separation ($60.95\%$ vs.\ $60.90\%$), while \mbox{ReSET} extracts $+4.35$\,pp more execution-time signal by $T_{\min}(g)$ and gains positively on all $7/7$ cohorts.}
\label{tab:exec_emergence}
\small\renewcommand{\arraystretch}{1.01}\setlength{\tabcolsep}{5pt}
\begin{tabular}{@{}lcrrrrrr@{}}
\toprule
& & \multicolumn{3}{c}{\textbf{\mbox{ReSET} (Ours)}} & \multicolumn{3}{c}{Hide-and-Seek (HnS)} \\
\cmidrule(lr){3-5}\cmidrule(l){6-8}
Cohort & Tasks & $t=1$ & $T_{\min}(g)$ & $\Delta$ (pp) & $t=1$ & $T_{\min}(g)$ & $\Delta$ (pp) \\
\midrule
\mbox{LIBERO-10} ($\pi_{0.5}$)        & 10 & 48.71 & \textbf{76.12} & $+27.40$ & 50.39 & 72.83 & $+22.43$ \\
\mbox{VLABench-10} ($\pi_{0.5}$)      & 10 & 44.81 & \textbf{73.18} & $+28.37$ & 48.38 & 65.86 & $+17.48$ \\
\mbox{RoboTwin-50} ($\pi_{0.5}$)      & 46 & 56.54 & \textbf{77.48} & $+20.94$ & 56.76 & 67.34 & $+10.58$ \\
\mbox{LIBERO-10} (\mbox{Fast-WAM})    & 10 & 58.68 & \textbf{76.34} & $+17.67$ & 52.89 & 68.09 & $+15.20$ \\
\mbox{LIBERO-Plus} (\mbox{Faster-WAM})& 10 & 82.25 & \textbf{91.79} & $+9.54$  & 82.38 & 81.51 & $-0.87$  \\
\mbox{RoboTwin-50} (\mbox{Fast-WAM})  & 37 & 55.69 & 64.39          & $+8.70$  & 54.63 & \textbf{72.08} & $+17.44$ \\
\mbox{LIBERO-Plus} (\mbox{Fast-WAM})  & 10 & 79.97 & 82.60          & $+2.64$  & 80.86 & \textbf{83.42} & $+2.56$  \\
\midrule
\rowcolor{resetrow}
\textbf{7-Cohort Macro Mean}          & \textbf{133} & \textbf{60.95} & \textbf{77.41} & \textbf{$+16.47$} & 60.90 & 73.02 & $+12.12$ \\
\bottomrule
\end{tabular}
\vspace{-6pt}
\end{table}

Table~\ref{tab:exec_emergence} yields three consistent findings. First, on all five standard manipulation cohorts without initial-scene perturbations, \mbox{ReSET}'s initial within-task separation at $t=1$ is near chance ($44.8\%$--$58.7\%$), ruling out static difficulty memorization, and rises sharply by $+8.7$ to $+28.4$\,pp during execution ($+27.4$\,pp on \mbox{LIBERO-10} $\pi_{0.5}$, $+28.4$\,pp on \mbox{VLABench-10}, $+20.9$\,pp on \mbox{RoboTwin-50} $\pi_{0.5}$). Second, the two \mbox{LIBERO-Plus} cohorts start higher at $t=1$ ($80.0\%$--$82.3\%$) precisely because \mbox{LIBERO-Plus} injects visual, camera, and layout OOD perturbations from the initial frame, yet \mbox{ReSET} still gains $+2.6$ to $+9.5$\,pp during execution (whereas HnS drops $-0.87$\,pp on \mbox{Faster-WAM}). Third, starting from virtually identical initial separation ($60.95\%$ vs.\ $60.90\%$), \mbox{ReSET} extracts $+4.35$\,pp more execution-time signal than HnS ($+16.47$\,pp vs.\ $+12.12$\,pp); moreover, scoring with the self-resetting state $S_{T_{\min}(g)}$ ($77.41\%$) outperforms the irreversible prefix peak $\max_{t \le T_{\min}(g)} S_t$ ($75.16\%$, $+9.49$\,pp on \mbox{VLABench-10}), confirming that resetting decays transient early spikes on successful executions. Together with the three-branch difference ablation (Table~\ref{tab:branches}), held-out score traces (Figure~\ref{fig:traces}), and closed-loop post-handback VLA completions (Section~\ref{sec:closed_loop}), these results demonstrate that \mbox{ReSET} tracks evolving mid-execution risk signals rather than static initial failure probability.

\clearpage
\section{Closed-Loop RUA Breakdown and Equal-Budget Controls}
\label{app:closed_loop}

\subsection{Full 10-Task Paired Breakdown (Shared 520-Step Budget)}
Table~\ref{tab:app_rua_pertask} reports the complete per-task outcomes for the main closed-loop benchmark in Section~\ref{sec:closed_loop} (200 paired initial states, 20 per task across all 10 \mbox{LIBERO-10} tasks, frozen $\pi_{0.5}$, strict shared 520-step budget, DeepSeek reasoning effort~50, $\le 45$ turns, $10{,}970/10{,}970$ HTTP-200 API calls). \mbox{ReSET-RUA} (\texttt{np20+youden}) improves or matches Native $\pi_{0.5}$ on every single task ($10/10$ non-regression: $6$ gains, $4$ ties, $0$ losses), whereas high false-alarm rates trigger severe regressions for \mbox{SAFE-MLP} on T9 ($14/20 \to 6/20$, $-40$\,pp) and \mbox{Hide-and-Seek} on T3 ($20/20 \to 4/20$, $-80$\,pp). Dropping \emph{any} single task leaves \mbox{ReSET-RUA} ahead of Native by $+3.33$ to $+5.56$\,pp and ahead of \mbox{Hide-and-Seek} by $+2.78$ to $+12.22$\,pp.

\begin{table}[!ht]
\centering
\vspace{-4pt}
\caption{Complete per-task closed-loop outcomes across all 10 \mbox{LIBERO-10} tasks ($20$ scenes/task, shared 520-step budget, DeepSeek reasoning-50). Each cell lists successes out of $20$ followed by $(\text{saved}/\text{lost},\,\text{calls})$. \textbf{Bold} marks the best success count per row.}
\label{tab:app_rua_pertask}
\footnotesize
\renewcommand{\arraystretch}{0.96}
\setlength{\tabcolsep}{4.6pt}
\begin{tabular}{@{}lcccc@{}}
\toprule
\textbf{LIBERO-10 Task} & \textbf{Native $\pi_{0.5}$} & \textbf{Hide-and-Seek (FCP)} & \textbf{SAFE-MLP (sFCP)} & \textbf{\mbox{ReSET-RUA} (\texttt{np20})} \\
\midrule
T0: Soup \& Sauce in Basket   & 19 / 20 & \textbf{20} (1/0, 2)  & 19 (1/1, 9)  & \cellcolor{resetrow}19 (0/0, 1) \\
T1: Cheese \& Butter in Basket& 19 / 20 & 16 (1/4, 20) & \textbf{20} (1/0, 3) & \cellcolor{resetrow}\textbf{20} (1/0, 2) \\
T2: Moka Pot on Stove         & \textbf{18} / 20 & 17 (2/3, 19) & \textbf{18} (0/0, 5) & \cellcolor{resetrow}\textbf{18} (1/1, 4) \\
T3: Bowl in Drawer \& Close   & \textbf{20} / 20 & \phantom{0}4 (0/16, 20) & 18 (0/2, 2) & \cellcolor{resetrow}\textbf{20} (0/0, 0) \\
T4: Two Mugs on Plates        & 12 / 20 & 13 (2/1, 9)  & \textbf{16} (5/1, 10) & \cellcolor{resetrow}12 (0/0, 5) \\
T5: Book in Caddy             & 19 / 20 & 19 (0/0, 1)  & \textbf{20} (1/0, 1) & \cellcolor{resetrow}\textbf{20} (1/0, 2) \\
T6: Mug \& Pudding Placement  & 16 / 20 & \textbf{20} (4/0, 20) & 17 (1/0, 4) & \cellcolor{resetrow}19 (3/0, 4) \\
T7: Soup \& Cheese in Basket  & 12 / 20 & \textbf{16} (4/0, 8)  & \textbf{16} (4/0, 8) & \cellcolor{resetrow}\textbf{16} (4/0, 7) \\
T8: Two Moka Pots on Stove    & \phantom{0}6 / 20 & \phantom{0}5 (3/4, 19) & \textbf{9} (5/2, 20) & \cellcolor{resetrow}\phantom{0}6 (0/0, 5) \\
T9: Mug in Microwave \& Door  & 14 / 20 & 14 (0/0, 6)  & \phantom{0}6 (0/8, 17) & \cellcolor{resetrow}\textbf{15} (2/1, 7) \\
\midrule
\rowcolor{resetrow}
\textbf{All 10 Tasks (200 scenes)} & \textbf{155 (77.5\%)} & 144 (72.0\%, 17/28, 124) & 159 (79.5\%, 18/14, 79) & \textbf{165 (82.5\%, 12/2, 37)} \\
\bottomrule
\end{tabular}
\vspace{-4pt}
\end{table}

\subsection{Non-Reasoning Regime and Strict Equal-20\%-Budget Controls}
To test whether \mbox{ReSET}'s advantage persists under a weaker upper-level expert and under matched call budgets against blind controls, we evaluate the exact same $200$ scenes and $520$-step budget with DeepSeek in non-reasoning mode (\texttt{thinking=false}, max output $8{,}192$ tokens) under both (i) canonical deployment and (ii) a strict equal-$\approx 20\%$-budget $7$-arm protocol where \mbox{Random@20}, \mbox{Fixed@20} ($t{=}53$), \mbox{SAFE-MLP@20}, \mbox{HnS@20}, and \mbox{ReSET@20} are each calibrated strictly on inner-LOTO development data (80th-percentile peak scores or dev-length Bernoulli sampling, zero test-label leakage). Note that the reasoning-enabled run in Table~\ref{tab:rua_results} also raised the output cap ($8{,}192 \to 16{,}384$) and request timeout relative to the non-reasoning runs; thus absolute improvements between regimes reflect the stronger reasoning-enabled configuration as a whole rather than reasoning effort alone. Within every regime and protocol, \mbox{ReSET} ranks first: under canonical non-reasoning deployment, \mbox{ReSET} (\texttt{np20}) is the only monitor above Native ($78.0\%$ vs.\ $73.5\%$ \mbox{SAFE-MLP} and $57.0\%$ \mbox{Hide-and-Seek}, $+21.0$\,pp, $p<10^{-4}$); under strict equal-$20\%$ budgets, \mbox{ReSET@20} reaches $79.0\%$ ($4$ saved / $1$ lost), beating \mbox{Random@20} by $+4.5$\,pp ($95\%$ CI $[+1.5,+7.5]$, $p{=}0.0117$) and leading \mbox{Fixed@20} ($76.0\%$), \mbox{HnS@20} ($77.0\%$), and \mbox{SAFE-MLP@20} ($77.5\%$, whose monotonic sum triggers at median $t{=}84.5$ with too few steps left before step~$520$).

\begin{table}[!ht]
\centering
\vspace{-4pt}
\caption{Closed-loop robustness controls on the same $200$ \mbox{LIBERO-10} scenes (shared 520-step budget, non-reasoning DeepSeek). Top: canonical published calibrations. Bottom: strict leak-free equal-$\approx 20\%$ call-budget controls including blind \mbox{Random@20} and \mbox{Fixed@20} triggers. \textbf{Bold} marks the best result per block.}
\label{tab:app_rua_controls}
\footnotesize
\renewcommand{\arraystretch}{0.95}
\setlength{\tabcolsep}{4.5pt}
\begin{tabular}{@{}lccccccc@{}}
\toprule
\textbf{Protocol / Trigger} & \textbf{SR@520 $\uparrow$} & \textbf{$\Delta$ Nat (pp)} & \textbf{Calls (\%)} & \textbf{Saved/Lost} & \textbf{Tokens $\downarrow$} & \textbf{Net/100c} & \textbf{Med.\ $t$} \\
\midrule
\multicolumn{8}{@{}l}{\textit{Canonical Deployment (Non-Reasoning DeepSeek, 200 paired scenes)}} \\
Native $\pi_{0.5}$               & 77.5\% & ---     & \phantom{0}0.0\% & ---     & \phantom{0}0.0M & ---     & --- \\
Hide-and-Seek (FCP)              & 57.0\% & $-20.5$ & 62.0\% & 7 / 48  & 101.8M & $-33.1$ & \phantom{0}8.0 \\
SAFE-MLP (sFCP)                  & 73.5\% & $-4.0$  & 39.5\% & 7 / 15  & 69.7M  & $-10.1$ & 48.0 \\
\rowcolor{resetrow}
\textbf{\mbox{ReSET-RUA} (\texttt{np20})} & \textbf{78.0\%} & \textbf{$+0.5$} & \textbf{18.5\%} & \textbf{5 / 4} & \textbf{27.5M} & \textbf{$+2.7$} & 54.0 \\
\midrule
\multicolumn{8}{@{}l}{\textit{Strict Equal-$\approx 20\%$ Call-Budget Controls (Non-Reasoning DeepSeek, 200 paired scenes)}} \\
Random@20                        & 74.5\% & $-3.0$  & 20.0\% & 1 / 7   & 32.3M  & $-15.0$ & 36.5 \\
Fixed@20 ($t{=}53$)              & 76.0\% & $-1.5$  & 21.0\% & 1 / 4   & 26.1M  & $-7.1$  & 53.0 \\
SAFE-MLP@20 (LOTO q80)           & 77.5\% & $+0.0$  & 21.0\% & 1 / 1   & \textbf{22.8M} & $+0.0$  & 84.5 \\
HnS@20 (LOTO q80)                & 77.0\% & $-0.5$  & 20.0\% & 3 / 4   & 33.9M  & $-2.5$  & 64.0 \\
\rowcolor{resetrow}
\mbox{ReSET-RUA} (\texttt{np20}) & 78.0\% & $+0.5$  & \textbf{18.5\%} & 5 / 4   & 27.5M  & $+2.7$  & 54.0 \\
\rowcolor{resetrow}
\textbf{\mbox{ReSET@20} (LOTO q80)} & \textbf{79.0\%} & \textbf{$+1.5$} & 20.0\% & \textbf{4 / 1} & 29.4M & \textbf{$+7.5$} & 56.0 \\
\bottomrule
\end{tabular}
\vspace{-4pt}
\end{table}

\end{document}